# A probability-anchored method for second-stage adjudication of suspected duplicate reports in pharmacovigilance: algorithm development and validation

G. Niklas Norén ✉, José Antonio Maza Larrea, Jim W. Barrett

Uppsala Monitoring Centre, Uppsala, Sweden

niklas.noren@who-umc.org

---

## Abstract

### Background

Pharmacovigilance aims to identify and assess adverse effects of medicines in real-world use, relying extensively on adverse event reports. Duplicate reports may distort statistical analyses and impede human review. The vast number of possible report pairs requires rapid, scalable screening, limiting the assessment depth. Modern duplicate detection methods combine statistical record linkage with machine learning and outperform rule-based approaches, but substantial rates of false positives and missed duplicates remain.

### Objective

To evaluate whether probability-anchored, context-sensitive adjudication can improve precision after duplicate screening, and to assess its effects on recall.

### Methods

We developed vigiTwin, a probability-anchored adjudication method that uses structured report data and contextual database frequencies. It can optionally use large language models to extract demographic and source-context information, but its subsequent classifications are deterministic. vigiTwin first assesses whether two reports are non-independent, then whether non-independent pairs likely describe the same case. Performance was evaluated in VigiBase, the WHO global database of adverse event reports. Precision was assessed using 50 human-labelled report pairs flagged as suspected duplicates by vigiMatch. Recall was assessed in three held-out test sets of externally sourced duplicates: FDA Gold (n=29), FDA Silver (n=84) and MHRA (n=100). Structured Case-Level Examination of apparent errors, correct classifications, and method disagreements contextualized aggregate performance evaluation and assessed uncertainty in reference labels.

## Results

Of the 50 vigiMatch-flagged pairs in the precision study, 39 were human-labelled duplicates (precision 78%; 65-87%). vigiTwin classified 40 of the 50 pairs as *duplicate*, of which 36 agreed with the human labelling (precision 90%; 77-96%). vigiTwin excluded 7 of 11 nominal vigiMatch false positives, but also 3 of 39 nominal true positives. Case-level examination identified potentially incorrect reference labels for six of vigiTwin's seven nominal errors in this set, with the remaining pair judged genuinely ambiguous. None of the reviewed correct vigiTwin classifications in this set showed an apparent reference-label issue. End-to-end recall after vigiTwin adjudication was 52% for FDA Gold and 39% for FDA Silver (both unchanged from vigiMatch alone), and 45% for MHRA (versus 47%). When applied to all pairs in the recall sets, vigiTwin recognised 69%, 70%, and 74% of reference duplicates. Of 17 sampled vigiTwin false negatives, 10 were judged genuinely ambiguous in VigiBase and four possibly incorrectly labelled.

## Conclusions

Second-stage adjudication with vigiTwin increased observed precision from 78% to 90% while retaining 92% of vigiMatch's nominal true positives. vigiTwin's ability to recognise around 70% of the duplicates in three reference sets suggests potential for higher end-to-end recall if combined with more sensitive duplicate screening. Structured case-level examination highlighted reference-label uncertainty concentrated among nominal vigiTwin errors, reflecting the difficulty of establishing duplicate status from incomplete and anonymised reports.

---

# 1. Introduction

Pharmacovigilance is the science and activities relating to the detection, assessment, understanding and prevention of adverse effects or any other medicine-related problem[1]. It relies extensively on the collection and analysis of individual case reports that describe suspected adverse effects during real-world use of medicines and vaccines[2–5]. Such reports are submitted by health care professionals, patients, and caregivers, and are collected and shared by pharmaceutical companies and regulatory authorities in national and international databases.

The same underlying case is sometimes represented by more than one report in the same database, a phenomenon referred to as report duplication[6–8]. This can distort statistical analysis and impede human review[9,10]. Identifying duplicate reports is difficult because reports describing the same case need not be identical; follow-up, retransmission, differences in information capture and coding, and translation can each lead to substantial variation[6–8,11–13]. Conversely, reports with sparse information can be identical and still describe different events, whereas more detailed reports with great similarity may describe otherwise related cases (e.g. reports for different patients from the same health professional, distinct adverse events (AEs) in the same patient, or different patients from the same study or scientific publication)[6,7]. Modern duplicate detection methods combine evidence across multiple report attributes and balance the amount of matching information with the mismatches[6,11,14–17]. Statistical record-linkage and machine-learning approaches are the current state of the art with substantially improved performance compared with earlier rule-based methods[7]. Still, around half of the pairs flagged as suspected duplicates may be false positives when otherwise related reports are considered non-duplicates[17]. This places a substantial burden on human operators in post-processing suspected duplicates and risks inadvertently removing relevant reports from analyses. At the same time, imperfect duplicate retrieval means duplicates remain and continue to distort analyses.

Duplicate screening in global pharmacovigilance databases must consider a potential search space of up to 10^15 report pairs, requiring computational optimization for very high throughput. VigiBase is the WHO global database of adverse event reports for medicines[18] currently contains 46.9 million active reports (Nov 2026). In its current deployment, vigiMatch assesses on the order of one billion report pairs per second and takes about three hours to complete a database-wide screen, even while eliminating most report pairs through heuristic filters. Such computational requirements constrain the information and analyses that can be applied during large-scale screening, creating an opportunity for more detailed, context-sensitive adjudication of the smaller set of suspected duplicate pairs. Effective second-stage adjudication might also allow upstream screening methods to prioritize recall, potentially improving overall duplicate detection performance of a serial approach.

## 1.1. Objective

To evaluate whether a probability-anchored adjudication method can improve precision, when applied as a second-stage adjudicator of suspected duplicate adverse event reports, and to assess its effect on recall.

---

# 2. Methods

## 2.1. Definitions

This study defines duplicate reports as unlinked reports describing the same adverse event in a given patient at a certain time, in line with earlier studies[7]. Reports may be related without meeting this definition. Examples include mother-child reports that describe the same adverse event from the perspectives of different individuals, distinct adverse events reported for the same patient, and reports for multiple patients described in the same scientific publication or originating from so-called summary cases where a reporter provides information for several individuals experiencing the same suspected ADR in a single report[8,19]. Such pairs were considered *Otherwise related* rather than *Duplicates* for the purpose of this study.

## 2.2. vigiTwin

Below is a high-level description of the vigiTwin duplicate adjudicator method in focus for this study. A fully detailed, technical description of the method is available in the study protocol published prior to study execution[20], with protocol deviations detailed separately[21].

### 2.2.1. Overall architecture

vigiTwin is designed to assess report pairs identified as suspected duplicates by an upstream screening method like vigiMatch[17]. It may not be computationally feasible to apply on its own in high-throughput screening. Its overall components and general architecture are visualized in Figure 1. The three main components are:

1. **Evidence construction**
   Structured (and optionally narrative) information is normalised into report- and pair-level evidence.
   *Report-level*
   For each report, vigiTwin stores structured report fields and can optionally use LLMs for targeted extraction of additional demographics and source-context information from case narratives.
   *Pair-level*
   Database-derived reporting frequencies quantify how common each pair’s shared drug and adverse event patterns are in relevant reporting populations.

2. **Independence assessment**
   Two forms of evidence establish non-independence directly: explicit links from one report to the other and shared source identifiers, like the DOI of a scientific paper. Otherwise, the system weighs the amount of matching information against how likely it is to occur by chance. Insufficient evidence to establish non-independence results in a classification of the pair as Unrelated.

3. **Relationship assessment**
   Pairs assessed as non-independent proceed to relationship assessment. Inconsistencies are interpreted against the strength of the positive matching evidence, with explicit links and source-context information informing the final classification.

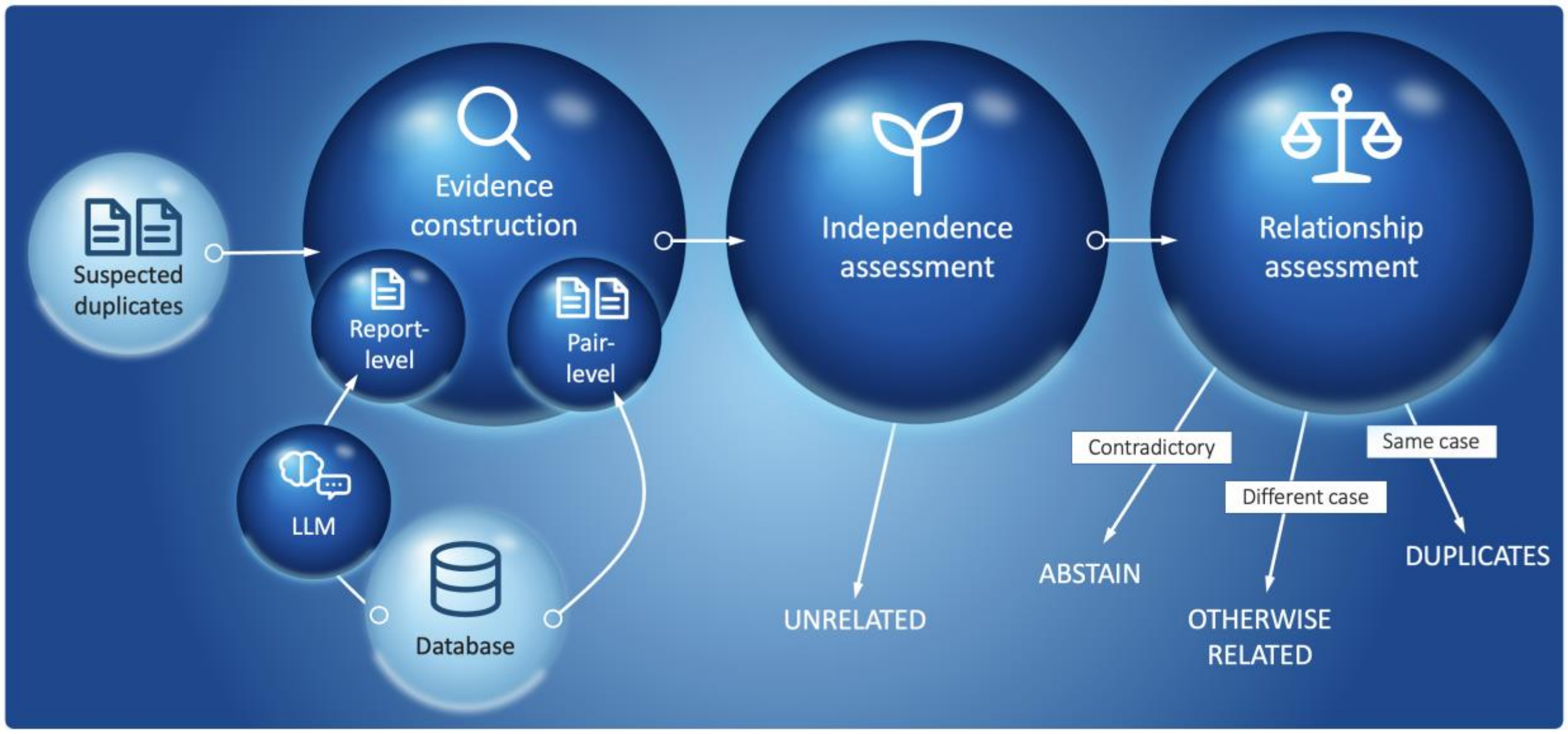

*Figure 1. General architecture of vigiTwin. In its primary configuration, LLM processing is confined to optional report-level extraction of narrative demographics and source-context evidence. Conditional on these, pair-level evidence construction and classification are deterministic.*

### 2.2.2. Evidence Construction

Structured information considered by vigiTwin includes: country of origin of the report; patient age, sex, height, and weight; drugs and their roles (suspected, interacting or concomitant); adverse events coded as MedDRA Preferred Terms (PTs) and their primary hierarchical groupings (Higher Level Terms HLT; Higher Level Group Terms HLGT, and System Organ Class SOC); drug and adverse event dates; report IDs; references to related report IDs from other reports; and literature-reference information (e.g. DOIs for scientific publications). Missing information does not generate matching evidence or inconsistencies.

A report-level LLM task extracts explicit patient age, sex, height, and weight information from free-text narratives. Values are extracted only when supported explicitly by the source text; qualitative descriptions such as "elderly" or "obese" are ignored. Extracted information is subsequently processed by the same deterministic comparison logic as structured data. Extracting free text information from narratives to enhance duplicate detection has previously been successfully implemented for the FDA Adverse Event Reporting System[14].

A separate report-level LLM task extracts source-context information, including source references (DOIs, PMIDs, trial registration numbers, protocol numbers, study names, article citation details), within-source identifiers (e.g. patient or case identifiers like "Patient 2"), along with flags reflecting whether a source appears to describe single or multiple patient contexts. Source identifiers are normalized by identifier type.

vigiTwin is not tied to a specific LLM model. Rather, different versions of GPT (4o, 5.4, 5.6) were used during its development and validation, without model-specific adaptations of prompts or scaffolding. For the performance evaluation results presented here, both report-level LLM extraction tasks were enabled and performed using GPT-5.6-Terra[22].

Clinical dates are stored as intervals reflecting their precision. For example, Nov 2026 is stored as [2026-11-01;2026-11-30]. An overall AE onset date is computed for each report, using explicit case-level onset dates when available and otherwise reverting to the earliest individual AE onset date that falls on or after the start date of each suspected drug.

For each pair of suspected duplicates, vigiTwin calculates database-derived reporting frequencies for the shared drugs, shared adverse events, and their combination. This is done with three different scopes: the global database; reports from the country of origin (if shared by the pair); and reports from the country of origin and year of reporting (if shared by the pair).

### 2.2.3. Independence Assessment

vigiTwin first assesses whether sufficient evidence exists to reject an independent origin of two reports. Two forms of direct evidence establish non-independence without requiring probabilistic computation: i) an explicit case-identifier link in which one report names an identifier for the other report in the database field '*Other case identifiers in previous transmissions*'; and ii) a confirmed shared source, such as a matching DOI, PMID, trial registration, or other sufficiently specific source identifier.

In the absence of direct evidence of non-independence, the method quantifies the rarity of the observed matching information and assesses the probability that two reports may present such a matching pattern, by chance:

- For report pairs from the same country in the same year, the context of this analysis is the corresponding country-year.
- For report pairs from the same country in different years, the context is all reports from that country.
- For other pairs, the context is the global database.

Within this reference population, two candidate anchor sets are identified: reports containing the shared drug pattern and reports containing the shared AE pattern. If either set contains fewer than 50 reports, the smaller of the two is selected as the anchor for subsequent analyses. Otherwise, the anchor is the intersection of the two sets, comprising reports with both the shared drug and AE patterns.

For additional matched features $f_1, \ldots, f_k$, probabilities $p_{f_i}$ are assigned, using contextual empirical frequencies for shared drug and AE sets and using inverse plausible-domain sizes for demographics (age, sex, height, weight) and clinical dates. For example, the probability for two patients to match on age in years is set to 1/80 based on an approximate span of 80 plausible values. The following features are accounted for as matching evidence: matching drugs (if drugs are not part of the anchor); matching AEs (if AEs are not part of the anchor); age; sex; height; weight; and clinical dates.

The composite probability of the observed matching pattern is computed as

$$p_{\text{obs}} = \prod_{i=1}^{k} p_{f_i}. \qquad (1)$$

Because an anchor containing $n_{\text{anchor}}$ reports has

$$M = \binom{n_{\text{anchor}}}{2} \qquad (2)$$

possible report pairs, the method applies a birthday-problem-inspired multiplicity adjustment to obtain an approximate measure of the probability for any of these pairs to exhibit the observed matching pattern:

$$P_{\text{match}} = 1 - (1 - p_{\text{obs}})^{M} \qquad (3)$$

and defines the match score as

$$L_{\text{match}} = -\log_{10}(P_{\text{match}}). \qquad (4)$$

Pairs with $L_{\text{match}} > 1$ are assessed as non-independent and proceed to relationship assessment. Pairs with $L_{\text{match}} \leq 1$ are classified as *Unrelated* because there is not sufficiently precise matching information to rule out coincidental similarity. That said, these calculations rely on conditional-independence approximations across matched features and an approximate independence assumption across overlapping pair opportunities so should not be viewed as a basis for formal hypothesis testing.

Additionally, a separate patient-specific matching score, $L_{\text{patient}}$, is calculated using matching demographics and clinical dates only. Unlike $L_{\text{match}}$, it excludes drugs and adverse events and does not apply the clinical-anchor multiplicity adjustment.

### 2.2.4. Relationship Assessment

For pairs assessed as non-independent, a second assessment of whether the two reports most likely describe the same underlying case is performed. Evidence against same-case identity is referred to as inconsistencies with four pre-specified severity levels (Table 1). Inconsistencies are identified across demographics, country of origin, clinically important drugs, adverse events, clinical dates, and temporal ordering. Missing values do not generate inconsistencies, and multiple or imprecise values for the same feature are handled conservatively by using the most concordant cross-report comparison.

*Table 1. Inconsistency severity levels*

| Severity | Interpretation |
| --- | --- |
| Minor | Small discrepancy compatible with common recording variability; mildly weakens same-case identity |
| Moderate | Clinically or descriptively meaningful discrepancy that weakens same-case identity |
| Strong | Substantial discrepancy that more strongly suggests different individuals |
| Decisive | Contradiction considered sufficient to preclude a same-case classification |

If one report says 'male' and the other 'female', it is considered a strong inconsistency, whereas different countries of origin are considered a minor inconsistency. A difference in patient age of at least 11 years is considered a decisive inconsistency, a difference of at least 5 years a strong inconsistency, a difference of at least 2 years a moderate inconsistency, and smaller differences are considered minor. Similar thresholds are used for differences in height and weight[20].

Drug inconsistencies are intended to identify key drugs present in one report that are absent from the other. The comparison is directional: all suspected or interacting drugs in the source report are compared with the complete drug list of the target report. If one or more are absent, a moderate inconsistency is recorded for that direction. Thus, a pair can receive zero, one, or two moderate inconsistencies for drugs, in total.

The default adverse event clinical picture assessment is deterministic and uses the primary MedDRA hierarchy for reported AEs. First, if no single PT occurs on both reports, it generates a global AE clinical picture inconsistency graded according to Table 2. Additionally, a directional analysis identifies unmatched AEs on the source report without a PT from the same HLT in the target report, generating a minor or moderate inconsistency in each direction, depending on the number and proportion of unmatched PTs. An LLM-based clinical picture assessor with the same output structure was reserved for secondary analyses. Its full specifications including prompts and scaffolding are in the published study protocol[20].

*Table 2. AE clinical picture global inconsistencies.*

| Most granular match | Severity |
| --- | --- |
| Shared PT | None |
| Shared primary HLT | Minor |
| Shared primary HLGT | Moderate |
| Shared primary SOC | Strong |
| No shared primary SOC | Decisive |

Inconsistencies in recorded clinical dates account for overall AE onset, onset dates of individual matched AEs at PT-level and start dates for individual matched drugs. Each unique source date contributes at most one inconsistency. When the same date generates inconsistencies across multiple fields, priority is given to overall AE onset, followed by suspected drug start, AE onset at PT-level, and concomitant drug start, in that order. Comparisons are made in both directions and findings are deduplicated across directions, retaining the less severe inconsistency.

In addition, a decisive inconsistency in temporal ordering is raised for pairs where the database date for one report precedes the other report's overall AE onset by more than 30 days. In the evaluated implementation, this date corresponds to the most recent report version in VigiBase rather than the date of initial receipt at the national pharmacovigilance centre (see protocol deviations[21]).

In the end, inconsistencies are combined in a composite inconsistency score

$$w_{\text{tot}} = 0.4 \cdot n_{\text{minor}} + 1 \cdot n_{\text{moderate}} + 3 \cdot n_{\text{strong}} + 100 \cdot n_{\text{decisive}}. \quad (5)$$

The amount of inconsistency tolerated for a same-case classification increases with the strength of positive matching evidence. Separate rules handle explicit case links and shared sources, including single-patient and multi-patient contexts and matching or conflicting within-source patient identifiers. See Table 3. The degree of inconsistency tolerated for a *same case* classification depends on $L_{\text{match}}$, $L_{\text{patient}}$, evidence from source-context information, and the presence of an explicit link between the reports.

*Table 3. Relationship assessment classifier. Higher rows take priority.*

| Evidence zone | Applied when | Same case if | Else |
| --- | --- | --- | --- |
| Identity | Shared source and either single-patient context or matching comparable individual identifiers | $w_{\text{tot}} < 4$ | Conflicting |
| Distinct | Shared source and differing comparable individual identifiers | N/A | Different case |
| Explicit link | One report explicitly references a case identifier belonging to the other | $w_{\text{tot}} < 4$ | Different case |
| Unresolved | Shared source without usable individual-identity evidence, or at least one report indicates multi-patient context (and neither indicates single-patient context) | $L_{\text{patient}} > 2$ and $w_{\text{tot}} < 1$ | Different case |
| Compelling matches | $L_{\text{match}} > 3$ | $w_{\text{tot}} < 4$ | Different case |
| Intermediate matches | $L_{\text{match}} > 2$ | $w_{\text{tot}} < 3$ | Different case |
| Limited matches | $L_{\text{match}} > 1$ | $w_{\text{tot}} < 1$ | Different case |

The mapping of the outcome from the two adjudication steps to the final classification is presented in Table 4.

*Table 4. Final classification.*

| Independence assessment | Relationship assessment | Final classification |
| --- | --- | --- |
| Insufficient evidence | - | Unrelated |
| Non-independent | Same case | Duplicates |
| Non-independent | Different case | Otherwise related |
| Non-independent | Conflicting | Abstain |

## 2.3. Performance evaluation

### 2.3.1. Setting

All analyses were carried out against a frozen version of VigiBase[18] from January 28 2026, using the WHODrug Global Sep 1 2025 release and MedDRA version 28.1. Reports listing a COVID-19 vaccine as suspected or interacting were excluded according to prespecified selection criteria.

Duplicate screening used vigiMatch[17] as deployed for routine use in VigiBase. Prior to the performance evaluation, three unintentional differences were identified between the original research and the deployed version. In the deployed version: i) correlation compensation was applied separately within matching drugs and matching adverse events so did not account for correlations across drugs and adverse events; ii) closed instead of open integration intervals were used when computing hit-miss mixture model scores for ages and dates of onset, which led to adjacent values such as 2025-03-22 and 2025-03-23 receiving nearly the same scores as exact matches; and iii) the heuristic that excludes reports with too low scores when matched against themselves was too aggressive due to a failure to fully account for explicit links. These differences may have affected the performance of vigiMatch in this study. The evaluation nevertheless reflects the performance of second-stage adjudication when applied to suspected duplicates identified by the version of vigiMatch currently deployed in VigiBase.

All confidential data processing and LLM-assisted extraction or analysis were performed within Uppsala Monitoring Centre's secure Azure OpenAI environment with data retention and model training disabled, ensuring no data transfer outside organisational control.

### 2.3.2. Reference Sets

Four reference sets were used. The UMC precision set included 50 suspected duplicates flagged by vigiMatch. The set was created by first sampling vigiMatch duplicate clusters and then randomly selecting one pair of suspected duplicates from each chosen cluster. This yields a cluster-weighted precision estimate that avoids over-representation of pairs from large clusters of linked reports. The pairs were labelled in March 2026 by study coauthor JAML before vigiTwin was developed. At around the same time, a set of equal size sampled in the same way was labelled by study coauthors JAML and GNN and subsequently used during vigiTwin method development and validation.

Recall was evaluated in held-out portions of 3 regulator-derived duplicate reference sets previously used to evaluate vigiMatch[17]. FDA Gold comprises 29 pairs from duplicate groups reviewed by at least 2 FDA safety reviewers with adjudication when required. FDA Silver comprises 84 pairs validated by a single FDA reviewer. The MHRA reference comprises 100 pairs identified through earlier-transmission case identifiers (the same field used to identify explicit links for vigiTwin), as in the earlier vigiMatch study. Duplicate clusters for each recall set were identified using single-link clustering, and one pair was sampled per selected cluster.

Prior to running performance evaluations, each reference set was characterized by the reports in its sampled pairs. Descriptive analyses included reporting year, country of origin, patient age and sex, narrative availability, common suspected or interacting drugs, and common MedDRA PTs.

### 2.3.3. Precision and Recall Evaluation

Because all 50 UMC pairs were selected from vigiMatch suspected duplicates, the proportion of pairs human labelled as duplicates is the vigiMatch precision within this sample. After applying vigiTwin to the same pairs, we calculated precision for serial use of vigiMatch and vigiTwin; conditional recall for vigiTwin (defined as the proportion of human-labelled duplicates flagged by vigiMatch that were retained by vigiTwin); the proportion of human-labelled vigiMatch false positives eliminated by vigiTwin. Proportions are reported with two-sided 95% Wilson score confidence intervals.

For each recall reference set, separately, we calculated the end-to-end recall of vigiMatch and vigiTwin when applied in series as a two-stage duplicate detection system and compared with vigiMatch’s recall on its own. To evaluate vigiTwin independently of vigiMatch, we supplied it with all reference duplicate pairs in the recall sets and determined its complete screening recall. Pairs in the recall set were further tabulated as retrieved by both methods, by vigiMatch alone, vigiTwin alone, or neither.

In post hoc analyses not specified in the pre-published study protocol, we estimated the uncertainty in the differences in precision before and after adjudication and in recall between vigiMatch and vigiTwin when the latter was applied to all reference pairs. For each comparison, the paired bootstrap distribution was calculated exactly by enumerating the possible outcomes under a multinomial distribution with probabilities estimated from the observed joint classifications. We derived 95% confidence intervals for the differences using the percentile method.

### 2.3.4. Structured Case-Level Examination

Structured Case-Level Examination (SCLE) as described in Norén et al (2026)[23] was prespecified to complement the aggregate performance estimates with diagnostic examination of representative apparent errors, correct classifications, and method disagreements[20]. Original human reference labels were unchanged. For the precision evaluation, up to 10 pairs were sampled from each available vigiTwin-versus-human comparison: true positive, false positive, false negative, and true negative. If a cell contained fewer than 10 pairs, all were reviewed. For each recall set, up to 5 pairs were sampled from each joint vigiMatch-vigiTwin stratum: both, vigiTwin only, vigiMatch only, and neither.

Two coauthors (GNN, JWB) independently reviewed each sampled pair using a predefined form. Structured dimensions included case difficulty; whether the reference label showed no apparent issue, was possibly incorrect, or represented a genuinely ambiguous case; whether any nominal error constituted a never event (misclassifications that would not be acceptable or could severely undermine trust); whether method behaviour was unexpected; whether incorrect or imprecise input data may have contributed to an error; and which stages (e.g. evidence construction) or feature domains (e.g. AE clinical picture) of vigiTwin were implicated. Where vigiMatch and vigiTwin disagreed, reviewers described the evidence or decision mechanism most plausibly explaining the difference. Reviewer disagreements were resolved through consensus arbitration that also involved the third coauthor (JAML), who had produced the original UMC precision set reference annotation.

SCLE reviewers had access to a detailed side-by-side overview of each report pair produced by vigiTwin, including color-coded matching evidence and inconsistencies. This overview provided a summary of the available evidence as viewed by vigiTwin, including its weights for different pieces of evidence. Reviewers also had access to human labelling and corresponding confusion-matrix or joint-method stratum for each pair because the purpose of SCLE was diagnostic examination.

### 2.3.5. Secondary Analyses

Three secondary analyses were prespecified. First, *Abstain* classifications were to be treated as duplicate positive. Second, *Abstain* and *Otherwise related* classifications were to be treated as duplicate positive, to assess broadening the set of pairs flagged for subsequent review or intervention. Third, the deterministic adverse event clinical picture assessor was to be replaced by the LLM-based assessor[20], while retaining the deterministic downstream classification framework.

### 2.3.6. Study execution

vigiTwin was developed through iterative refinement of its architecture, configurable hyperparameters and decision thresholds, LLM prompts, and analysis procedures. This process was informed by a reference set of 52 report pairs (38 human-labelled duplicates and 14 non-duplicates) annotated by co-authors JAML and GNN and dedicated to method development and validation. Examination of vigiTwin classifications and their underlying evidence in relation to the human-assigned reference labels informed successive methodological refinements, with hyperparameters and decision thresholds selected through expert judgment rather than automated optimization. The development set was obtained using a similar sampling procedure to that of the UMC precision test set but was independent of it, with no report pairs from the same vigiMatch clusters contributing to both sets. The development phase concluded with the freezing of the vigiTwin model version and publication of the study protocol on the Open Science Framework[20], before performance evaluation began and the test sets were first accessed by the co-author responsible for method development.

Three deviations were documented after the implementation freeze and study protocol publication[21]:

1. To prevent reference leakage, earlier-transmission case identifiers in ICH E2B(R3) C.1.9.1.r.2, were withheld from vigiMatch in the evaluations against the MHRA recall set, which identifies its reference duplicates based on this field. The same exclusion was already prespecified for vigiTwin in the study protocol.

2. Computational aggregation of the SCLE consensus outputs required two narrowly scoped implementation corrections: preserving intentionally empty implicated-feature-domain arbitration values and removing an unintended requirement that consensus output preserve the serialization order of the frozen sample. Neither correction affected the preceding analyses or human assessments. Frozen upstream artifacts were hash-verified before and after finalization.

3. The evaluated vigiTwin implementation used the VigiBase database date, corresponding to the most recent report version, rather than the date of initial receipt at the national pharmacovigilance centre, for temporal inconsistency assessment. This discrepancy was identified after completion of the evaluation and is documented for correction in a subsequent software version.

---

# 3. Results

## 3.1. Reference Sets Characteristics

The four reference sets differed substantially in provenance and report characteristics (Table 5). The UMC precision set was geographically heterogeneous, whereas both FDA recall sets contained only US reports and the MHRA set was overwhelmingly from the United Kingdom. The extent of missing data on age and sex varied, and the two FDA reference sets had a predominance of certain medicinal products and adverse events, consistent with having been derived from select case series.

*Table 5. Characteristics of the evaluation reference sets. Percentages use the number of unique reports as denominator.*

| | UMC precision | FDA Gold | FDA Silver | MHRA |
|---|---|---|---|---|
| *Pairs, n* | 39 duplicates<br>11 non-duplicates | 29 duplicates | 84 duplicates | 100 duplicates |
| *Reporting years* | 2005-2025 | 2005-2020 | 2005-2021 | 2009-2022 |
| *Geographic distribution* | North America 47%;<br>Asia 28%;<br>Europe 21%;<br>Africa 2%;<br>South America 2% | United States 100% | United States 100% | UK 98% |
| *Age, median (IQR) years* | 57 (42-68) | 55 (40-66) | 50 (22-65) | 56 (34-70) |
| *Missing age* | 18% | 47% | 29% | 23% |
| *Missing sex* | 8% | 19% | 4.8% | 8% |
| *Top 5 drugs* | cyclophosphamide 4%<br>fluticasone/vilanterol 4%<br>ipilimumab 4%<br>nivolumab 4%<br>abacavir 2% | enoxaparin 24%<br>azacitidine 17%<br>meclozine 14%<br>erenumab 10%<br>exenatide 10% | tofacitinib 18%<br>etanercept 14%<br>pimecrolimus 12%<br>methotrexate 11%<br>adalimumab 10% | etanercept 6%<br>metformin 5%<br>methotrexate 5%<br>mirtazapine 4.5%<br>prednisolone 4.5% |
| *Top 5 adverse events* | rash 8%<br>hypersensitivity 7%<br>dyspnoea 6%<br>death 5%<br>malaise 5% | injury associated with device 24%<br>diabetic ketoacidosis 17%<br>cardio-respiratory arrest 8.6%<br>exposure during pregnancy 8.6%<br>needle issue 8.6% | cerebrovascular accident 11%<br>drug ineffective 9.5%<br>alopecia 8.9%<br>dyspnoea 8.9%<br>pain 8.3% | malaise 9%<br>arthralgia 7.5%<br>fatigue 6.5%<br>diarrhoea 6%<br>drug ineffective 6% |

## 3.2. Precision Evaluation

Of the 50 vigiMatch-positive UMC pairs, 39 were human-labelled duplicates and 11 non-duplicates. vigiMatch precision in this set was 78% (39/50; 95% CI 65%-87%). vigiTwin classified 40/50 pairs in the precision set as *duplicate*. Of these, 36 agreed with the human labelling whereas 4 were human-labelled *non-duplicate*, giving vigiTwin a precision of 90% (36/40; 95% CI 77%-96%). Among the 39 human-labelled duplicate pairs flagged by vigiMatch, 36 were classified as duplicate by vigiTwin, corresponding to conditional recall of 92% (36/39; 95% CI 80%-97%). See Figure 2. The 95% bootstrap confidence interval for the increase in precision by 12 percentage points, from 78% to 90%, was 3.7–22 percentage points.

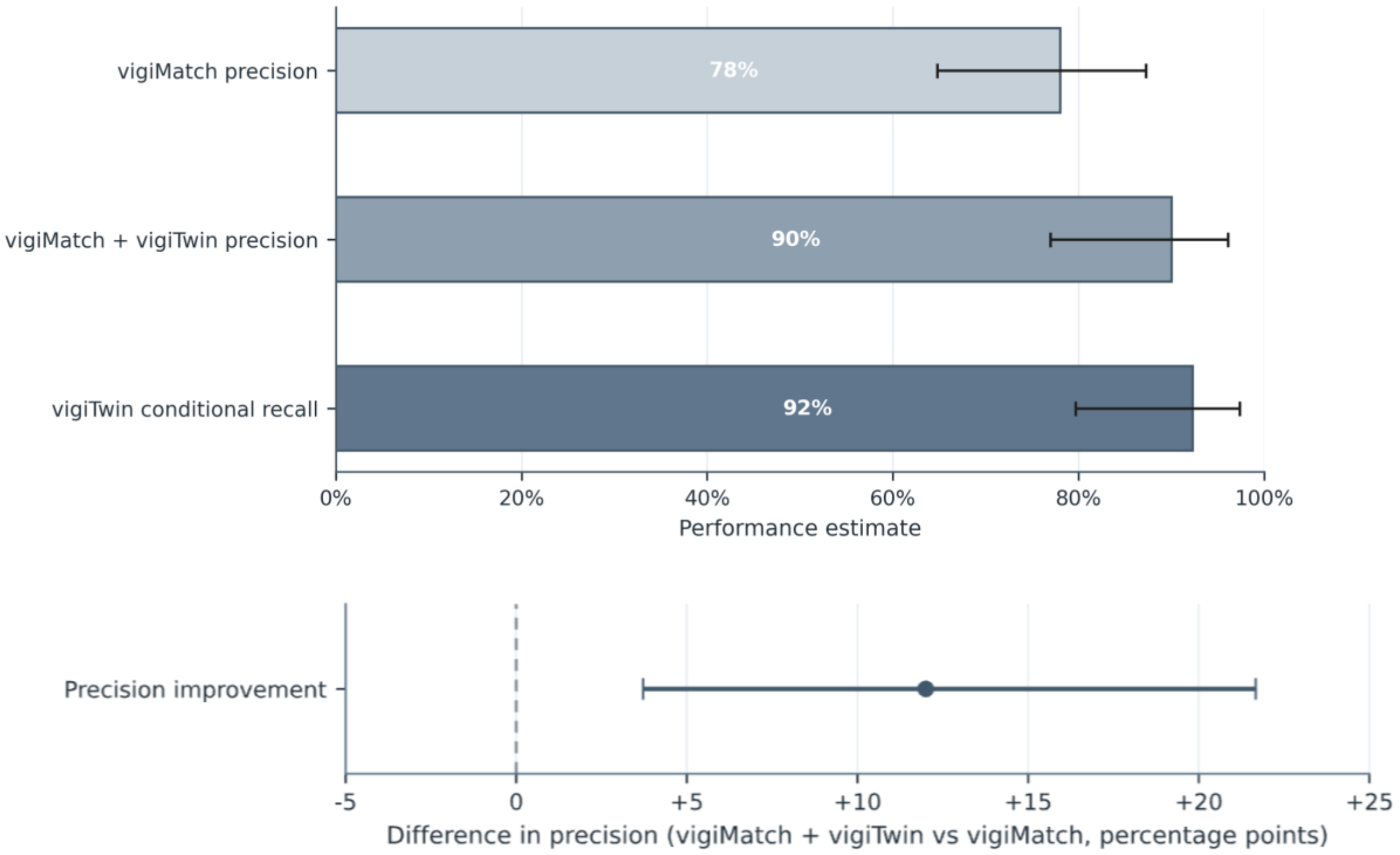

*Figure 2. Performance in the UMC precision set. Conditional recall is the proportion of human-labelled duplicate pairs in this set that were retained by vigiTwin. Error bars in the top panel are 95% Wilson score confidence intervals. The bottom panel presents the difference in precision, in percentage points, between serial use of vigiMatch and vigiTwin and use of vigiMatch alone, with error bars reflecting 95% percentile paired bootstrap confidence intervals.*

vigiTwin rejected 7/11 human-labelled false-positive vigiMatch pairs (64%; 95% CI 35%-85%) but also 3 of 39 nominal true positives. There were no abstentions. The binary cross-classification is shown in Figure 3. Of the 3 false negatives, 1 was assigned *otherwise related* and 2 *unrelated*. Of the 7 true negatives, all were assigned *unrelated*.

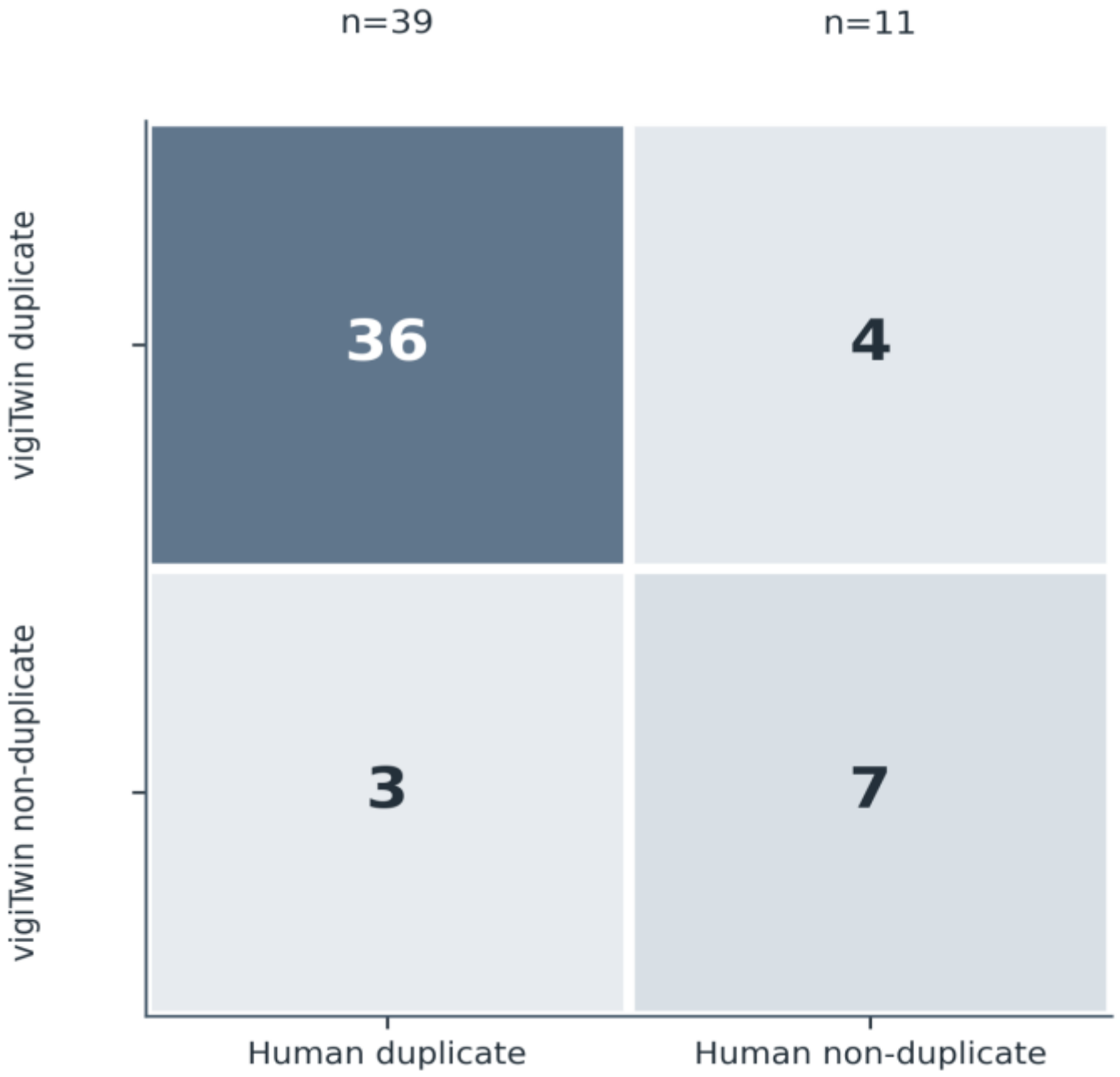

*Figure 3. Cross-classification of pairs in UMC precision set according to human labelling and vigiTwin classification.*

## 3.3. Recall Evaluation

Primary recall results are shown in Figure 4.

In FDA Gold, vigiMatch retrieved 15/29 reference pairs (52%; 95% CI 34%-69%) all of which were retained by vigiTwin. When vigiTwin was applied to all 29 reference pairs, it classified 20 as duplicates, corresponding to 69% complete screening recall (95% CI 51%-83%).

In FDA Silver, vigiMatch retrieved 33/84 pairs (39%; 95% CI 30%-50%), and all 33 were retained by vigiTwin. Applied to all 84 reference pairs, vigiTwin classified 59 as duplicates, corresponding to 70% complete screening recall (95% CI 60%-79%).

In the MHRA set, using the link-disabled vigiMatch and vigiTwin configurations, vigiMatch retrieved 47/100 reference pairs (47%; 95% CI 38%-57%) and vigiTwin retained 45 of these, giving end-to-end recall of 45% (95% CI 36%-55%). Applied to all 100 MHRA reference pairs, vigiTwin classified 74 as duplicates, corresponding to 74% complete screening recall (95% CI 65%-82%).

When applied to all reference pairs, vigiTwin achieved higher recall than vigiMatch in all three reference sets. The absolute differences were 17.2 percentage points for FDA Gold (95% bootstrap CI 3.4–31.0), 31.0 percentage points for FDA Silver (95% bootstrap CI 21.4–40.5), and 27.0 percentage points for MHRA (95% bootstrap CI 18.0–37.0).

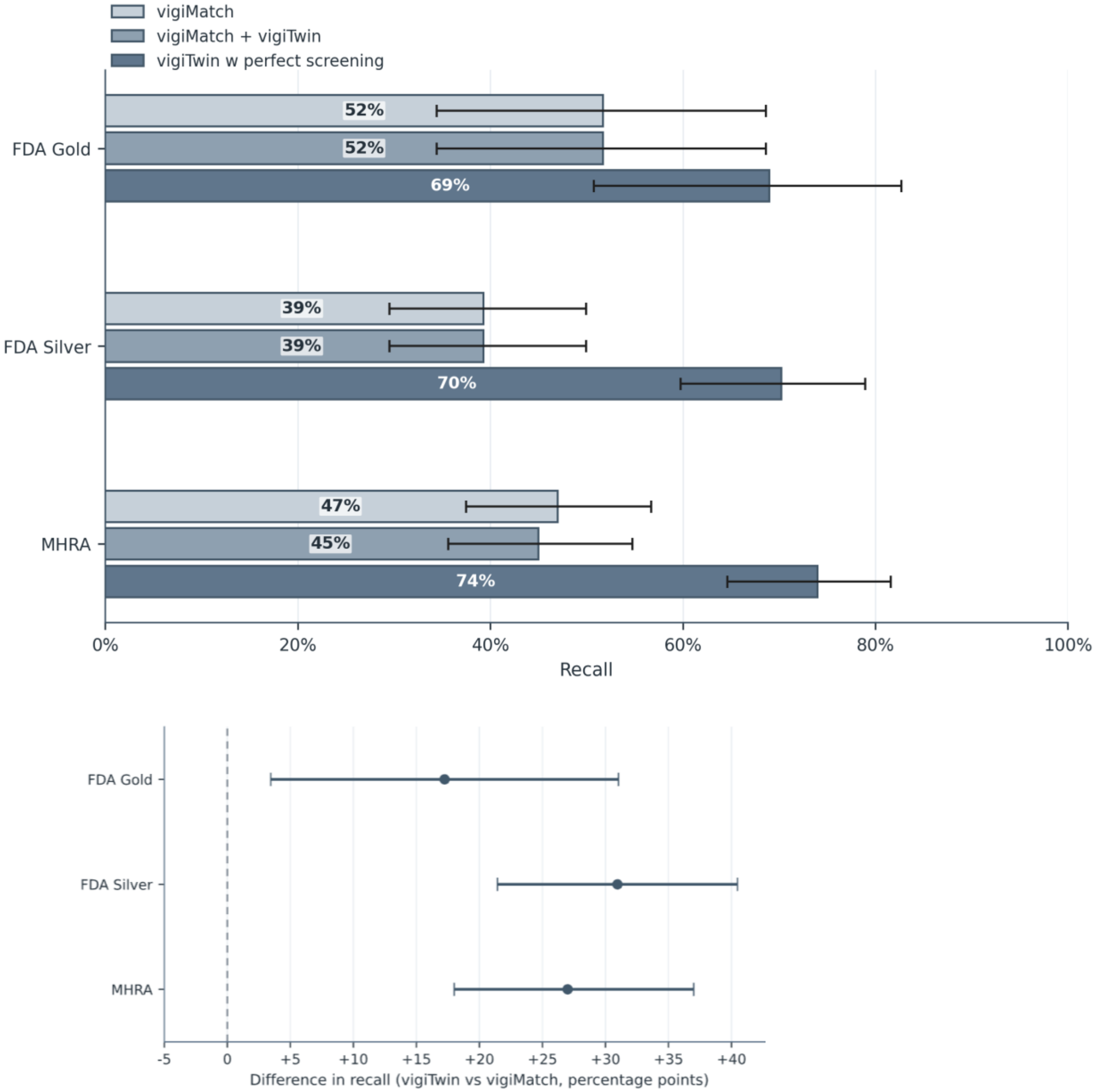

*Figure 4. Recall across the 3 reference sets. Error bars in the top panel are 95% Wilson score confidence intervals. The bottom panel presents differences in recall, in percentage points, between vigiTwin under complete screening and vigiMatch alone, with error bars reflecting 95% percentile paired bootstrap confidence intervals.*

The overview of true positive classifications in Table 6 shows that when applied to all reference pairs, vigiTwin correctly recognised several duplicates that were not retrieved by vigiMatch: 5 in FDA Gold, 26 in FDA Silver, and 29 in MHRA, improving recall by 17 to 31 percentage points as shown in Figure 4.

*Table 6. vigiMatch and vigiTwin true positive classifications for each of the recall reference sets.*

| | FDA Gold | FDA Silver | MHRA |
| --- | --- | --- | --- |
| *Both* | 15 | 33 | 45 |
| *vigiTwin only* | 5 | 26 | 29 |
| *vigiMatch only* | 0 | 0 | 2 |
| *Neither* | 9 | 25 | 24 |
| *Total* | 29 | 84 | 100 |

## 3.4. Structured Case-Level Examination

For the precision analysis, all 7 nominal vigiTwin errors (4 false positives and 3 false negatives) were included in SCLE. Consensus review classified 6/7 as having a *possibly incorrect reference label* and the remaining pair as *genuinely ambiguous*. Thus, none of the 7 discordant pairs was judged to represent an unambiguous vigiTwin error against a clearly correct reference label. These judgments did not alter the primary cross-classification or performance estimates. The SCLE also included 17 correct classifications. No reviewed true positive (n=10) or true negative (n=7) vigiTwin classification from the precision analysis showed an apparent reference label issue.

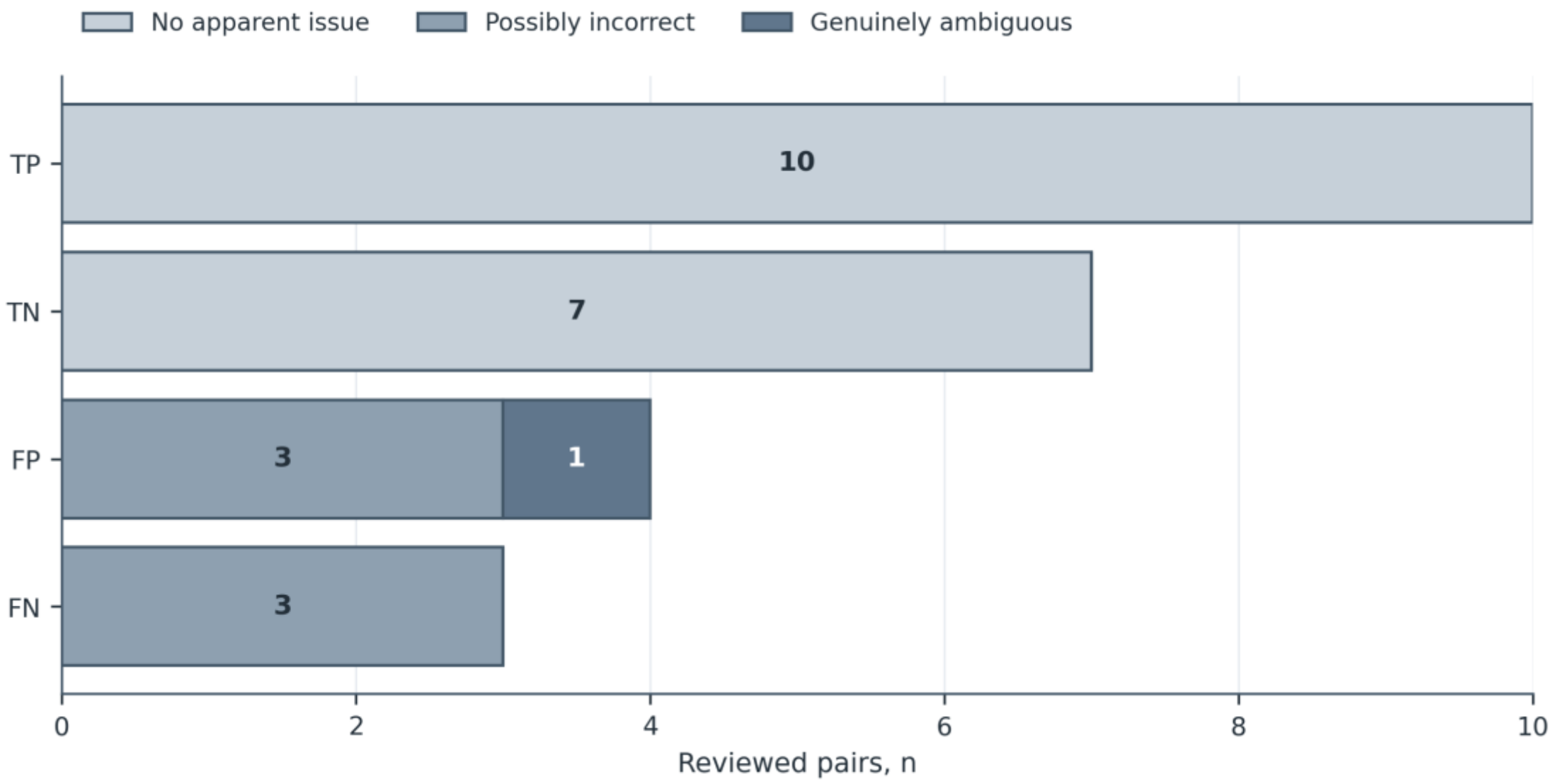

*Figure 5. Assessment of human reference labels in UMC precision set, by classification outcome. TP = True Positive; TN = True Negative; FP = False Positive; FN = False Negative.*

For the recall analyses, SCLE indicated high concentrations of genuinely ambiguous pairs among vigiTwin false negatives, as shown in Figure 6. Of 17 sampled vigiTwin false negatives, 10 were judged genuinely ambiguous in VigiBase and four were marked as possibly incorrectly labelled. In other words, they contained duplicate-labelled pairs for which the information available in VigiBase did not permit confident classification as duplicates. In contrast, no sampled vigiTwin true positive was judged to have an apparent reference-label issue and only one to be genuinely ambiguous, according to the SCLE.

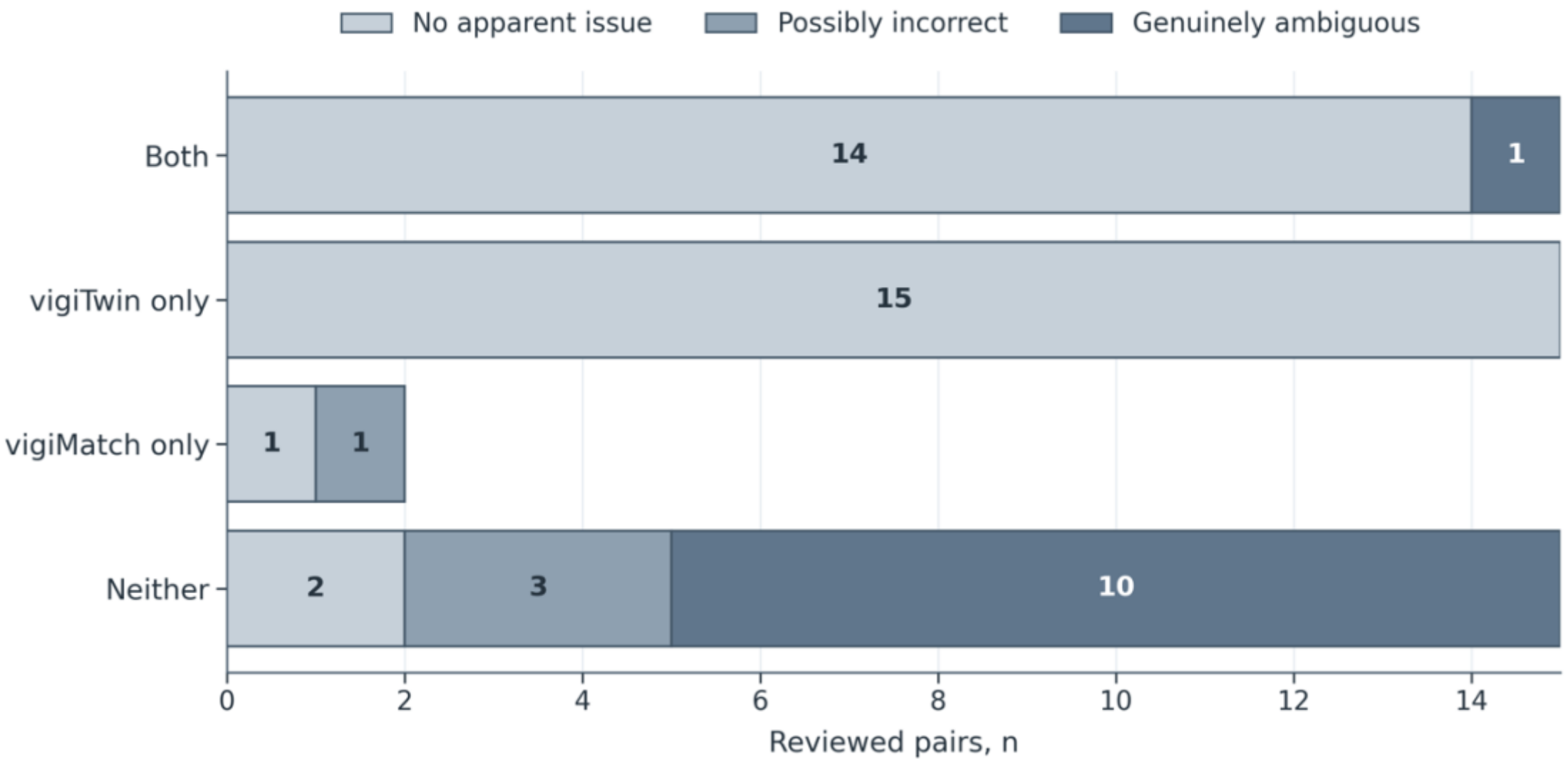

*Figure 6. Assessment of reference duplicate labels across the three recall sets, by classification outcomes for vigiMatch and vigiTwin.*

Qualitative review of report pairs during SCLE highlighted several limitations of the current vigiTwin implementation that represent opportunities for future improvement. These are illustrated below using selected masked report pairs presented in the Supplementary Material.

- Pair 8 received a substantial match score contribution from matching patient weights recorded in kilograms to two decimal places. However, these values appear to have been converted from integer values in pounds. The current implementation assumes a domain size of $40 \times 100 = 4,000$ possible values for weights recorded to two decimal places in kilograms, overstating the evidence provided by such matches.
- Pair 6 received a substantial match score contribution from six matching AEs, although the two reports list one and nine additional unmatched AEs, respectively. Pair 10 exhibits a similar pattern. In its independence assessment, vigiTwin currently does not account for the greater number of possible matching subsets when larger numbers of AEs are reported in either or both reports.
- The anchor for pair 14 comprises nearly 70,000 reports because the two reports share no MedDRA PTs and match on a single commonly reported drug. vigiTwin does not currently consider matches at higher levels of the MedDRA hierarchy when defining the anchor. Including the shared HLT, *Breast and nipple neoplasms malignant*, in the anchor definition would reduce the anchor size to fewer than 50 reports within the same country-specific reporting context.

## 3.5. Secondary Analyses

No pair received a vigiTwin *Abstain* classification in the primary performance evaluation, so the planned secondary analysis including *Abstain* in the positive class was not performed.

### 3.5.1. Including otherwise related in positive class

Broadening vigiTwin's positive class to include *Otherwise related* had little effect on precision, which remained at 90% (36/40 vs 37/41), while conditional recall increased from 92% to 95%. It should be noted that the nominal additional duplicate in this secondary analysis was flagged as possibly incorrectly labelled in the SCLE which agreed with vigiTwin that this pair is likely otherwise related.

In the recall sets, treating *Otherwise related* as positive left FDA Gold complete screening recall for vigiTwin unchanged at 69% (20/29), increased it for FDA Silver from 70% (59/84) to 76% (64/84), and increased it for MHRA from 74% (74/100) to 82% (82/100). End-to-end recall remained 52% in FDA Gold and 39% in FDA Silver and increased from 45% to 47% in MHRA.

### 3.5.2. LLM-based AE clinical picture assessment

The secondary analysis replacing the deterministic AE clinical picture evaluation with the LLM-based assessor had limited impact. While it altered the inconsistency score in 102/263 (39%) report pairs, it changed the final adjudication in only 5/263 (1.9%). Among the 102 pairs whose inconsistency score changed, 93 decreased and 9 increased. See Table 7.

*Table 7. Effect of replacing vigiTwin's default deterministic method with an LLM-based assessor for identifying AE clinical picture inconsistencies (executed only for pairs that pass independence assessment). All percentages are relative to the total number of pairs.*

| | Pairs | Assessed | Score changed | Classification changed | Performance impact |
|---|---|---|---|---|---|
| *FDA Gold* | 29 | 20 | 11↓ 0↑ | 0 | - |
| *FDA Silver* | 84 | 64 | 30↓ 4↑ | 2 | Complete screening recall 59/84 (70%) → 61/84 (73%) |
| *MHRA* | 100 | 82 | 39↓ 3↑ | 3 | Complete screening recall 74/100 (74%) → 75/100 (75%) |
| *UMC* | 50 | 41 | 13↓ 2↑ | 0 | - |
| ***Total*** | **263** | **207 (79%)** | **93↓(35%) 9↑(3.4%)** | **5 (1.9%)** | |

No individual classifications changed for FDA Gold or UMC. Two additional duplicate pairs for each of FDA Silver and MHRA were retrieved when using the LLM AE clinical picture assessment, whereas one pair for MHRA was missed (resulting in a net increase of one recalled duplicate for MHRA). None of the differentially classified pairs had been retrieved by vigiMatch, so end-to-end recall was unaffected.

---

# 4. Discussion

This study developed and evaluated a two-stage duplicate detection architecture for pharmacovigilance, combining rapid first-stage screening with in-depth, context-sensitive second-stage adjudication. In our evaluation, serial adjudication increased nominal precision from 78% for vigiMatch duplicate screening when used alone to 90% after adjudication with vigiTwin (95% CI for the increase in precision: 3.7-22 percentage points). At the same time, vigiTwin retained 92% of vigiMatch's true positives. The recall studies showed that when every pair was supplied to vigiTwin, it correctly recognised 69% of FDA Gold, 70% of FDA Silver, and 74% of MHRA reference duplicates, compared with 39-52% for vigiMatch alone. When used in series, vigiTwin retained every duplicate retrieved by vigiMatch in the two FDA sets while dropping recall by 2 percentage points for the MHRA set.

The structured case-level examination of vigiTwin misclassifications suggested that some nominal errors may reflect uncertainty in the reference classifications rather than clear failures of the adjudicator. In re-examination, all 7 vigiTwin misclassifications in the precision study were marked as genuinely ambiguous (1) or possibly incorrectly labelled (6) pairs. Similarly, 14 of 17 sampled vigiTwin false negatives across the three recall sets were marked as genuinely ambiguous (10) or possibly incorrectly labelled (4), based on the information available in VigiBase. They may reflect true method errors, errors in human labelling or an inherent ambiguity in the available information in this anonymised (and sometimes very sparse) database, which means human assessors cannot always confidently recognize duplicates.

The presentation of contextual database frequencies likely made it easier to recognise some duplicates for human assessors in this study than in earlier research for VigiBase[6,17]. Without contextual information, it is difficult to appreciate and fully account for the strength of evidence of matching sets of drugs and adverse event terms or of matching clinical dates. vigiTwin supports human assessment of suspected duplicates by presenting probability-based matching evidence and pre-defined inconsistency levels (see Supplementary Material). Use of such information during Structured Case-Level Examination but not during the original annotation of the precision set may explain why several pairs were marked as possibly incorrectly labelled. At the same time, reviewers’ access to original labels, method classifications, and vigiTwin's structured representation of the evidence introduces a risk of confirmation bias. The SCLE findings should therefore be viewed as diagnostic insights into method behavior and reference-label uncertainty, only.

The 78% precision of vigiMatch in this study is markedly higher than the 54% reported earlier[17] but the two metrics are not directly comparable. This study sampled at most one report pair per vigiMatch cluster of suspected duplicates whereas the earlier study sampled suspected duplicate pairs regardless of cluster. Large clusters of linked suspected duplicates generate very many pairwise associations, and more often correspond to otherwise related reports. The precision test set was produced by a single annotator and SCLE identified substantial ambiguity for several pairs. The recall sets come from two specific countries and should not be assumed representative of all duplicates in VigiBase.

Despite the relatively small reference sets, the paired bootstrap confidence intervals excluded zero for the observed improvement in precision and for the differences in recall between vigiMatch and vigiTwin under emulated complete screening. At the same time, the bootstrap confidence intervals assume that empirical distributions adequately represent the population distributions, which may not be the case in small samples. For example, the absence of reference duplicates detected exclusively by vigiMatch in the two FDA sets precluded such outcomes in their bootstrap distributions.

While including pairs classified as Otherwise related by vigiTwin as suspected duplicates improved nominal recall, with essentially unchanged precision, this result should be interpreted cautiously. Only one pair in the precision set was classified as otherwise related by vigiTwin and while this pair was human labelled as duplicate, SCLE considered this label possibly incorrect.

In its primary configuration, vigiTwin uses LLMs for conversion of free text information to structured data at the report-level, whereas pair-level evidence construction and final decision logic are deterministic conditional on the extracted data. The limited reliance on LLMs during execution has computational advantages and provides a clear audit trace that can support error analysis and method refinement. The incorporation of expert-defined model features, architecture and parameters can be an advantage in the absence of large, high-quality annotated reference sets based on which to train machine learning models. On the other hand, adaptations to other settings or in response to data drift will require human input.

During early-stage method development, we explored direct use of LLMs to perform the adjudication task but did not achieve sufficient performance - even after scaffolding multiple LLM sub-tasks within a deterministic decision logic (unpublished results). This was based on LLMs available in early 2025 (primarily GPT-4o) and has not been repeated with state-of-the-art LLMs available at the time of this writing (Nov 2026). Use of an LLM for AE clinical picture assessment changed inconsistency scores for 39% of the report pairs, predominantly reducing them, but altered the final classification for only 1.9%.

Computational optimisation and evaluation of scalability were out of scope for this study. While the LLM-assisted evidence extraction in vigiTwin is performed at report-level and reused across pairwise assessments, other method components may be less amenable to precomputation. These include the context-dependent database frequencies for potentially large sets of drugs and AEs and the assessment of clinical date matches and inconsistencies between two reports. vigiTwin may therefore continue to rely on a more scalable duplicate screening method. Computational optimisation and systematic evaluation of scalability are nevertheless important areas for future research.

The qualitative review of report pairs during SCLE identified several opportunities for refinement of vigiTwin's deterministic components. These include accounting for the effective rather than nominal precision of numerical measurements, accounting for the number of possible matching subsets of AEs in the independence assessment, and considering higher levels of the MedDRA hierarchy when defining anchors. A related opportunity is to consider secondary MedDRA hierarchical associations when assessing AE inconsistencies, to better capture clinical adjacency. For example, this would allow PTs such as *sarcoidosis* and *sarcoidosis of lymph node* to match at the HLT level rather than yield a decisive inconsistency based on their different primary SOCs.

AI coding assistants facilitated the development of vigiTwin and supported systematic comparisons between the implementation and its documentation. These comparisons helped identify discrepancies and improve the fidelity of the study protocol and manuscript to the evaluated implementation. More generally, the use of AI coding assistants to develop deterministic classifiers may enable methodological sophistication while retaining computational efficiency, auditability and reproducibility. It can allow human method developers to remain in control throughout the development process, exercising scientific judgement over design choices and ensuring that the resulting methods are adequately understood and validated.

This study showed how vigiTwin performs together with the existing vigiMatch implementation and, separately, under emulated complete screening. Future research may evaluate the end-to-end precision, recall, and computational cost of vigiTwin when paired with more sensitive upstream duplicate screening methods. When the elimination of difficult false positives can be delegated to second-stage adjudication, screening methods can be optimized for recall. One straightforward option with vigiMatch would be to lower its threshold for suspected duplicates. Beyond that, it may be possible to improve vigiMatch’s recall by having it account for some of the additional information used by vigiTwin, like patient weight, drug start dates or source-case information, especially when available as structured information.

vigiTwin was not designed around a unique property of vigiMatch and can equally be combined with other duplicate screening methods. For databases with richer information than the global, anonymized adverse event reports in VigiBase, one may consider extensions of vigiTwin to account for fields like patient initials or birth dates. However, the proportions and types of false positives will vary, and using vigiTwin in other databases or in series with other screening methods requires dedicated performance evaluations.

More extensive performance evaluations of two-stage duplicate detection using richer case information from national regulatory authorities are warranted. Such studies could also help establish whether the status of report pairs judged ambiguous in VigiBase can be reliably determined when additional information is available.

## 4.1. Conclusions

Second-stage adjudication with vigiTwin increased observed precision from 78% to 90% while retaining 92% of vigiMatch's nominal true positives. vigiTwin's ability to recognise around 70% of the duplicates in three reference sets suggests potential for higher end-to-end recall if combined with more sensitive duplicate screening. Structured case-level examination highlighted reference-label uncertainty concentrated among nominal vigiTwin errors, reflecting the difficulty of establishing duplicate status from incomplete and anonymised reports. These findings support continued research on two-stage approaches to duplicate detection where screening is optimized for computational efficiency and recall, while adjudication assesses pairs in more depth to improve precision.

---

# Acknowledgments

The authors are indebted to the members of the World Health Organization (WHO) Programme for International Drug Monitoring who contribute reports to VigiBase. However, the opinions and conclusions of this study are not necessarily those of the various member organizations nor of the WHO. Bushra Riaz-Syeda helped sample the UMC precision reference set and implemented scripts that were used to present report information during human labelling. Sara Hedfors Vidlin provided VigiBase expert advice. Angnis Schmidt-May gave constructive feedback that helped improve the final version of the manuscript. Cristina Fernandez-Fernandez and Edurne Lázaro-Bengoa proposed improvements to the presentation of suspected duplicate pairs to human assessors. Oanh Dang and Monica A. Muñoz provided support and advice to create and analyse the FDA Gold and FDA Silver reference sets. Phil Tregunno provided support and advice required to create and analyse the MHRA reference set.

---

# Declarations

## Conflicts of Interest

None declared.

## Data Availability

The data that support the findings of this study are not publicly available. Access to the data is restricted based on the conditions for access within the WHO Programme for International Drug Monitoring. Subject to these conditions, data are available from the authors on reasonable request.

## Code Availability

The code for vigiTwin duplicate adjudication and its performance evaluation is available from https://github.com/Uppsala-Monitoring-Centre/vigiTwin[24]. The performance evaluation was conducted using vigiTwin version 0.9.2 for the main analysis and version 0.9.3 for finalization of the Structured Case-Level Examination (SCLE). Version 0.9.3 introduced a narrowly scoped correction to the handling of arbitration decisions during SCLE finalization, without affecting the preceding evaluation steps. The publicly released version 1.0.0, cited here, contains the same source code as version 0.9.3, with additional changes limited to packaging, licensing, and documentation.

## Supplementary material

Illustrative report pairs from the performance evaluation of vigiTwin

## Authors' Contributions

Conceptualization: GNN

Data curation: GNN, JAML

Formal analysis: GNN (lead), JWB (supporting)

Methodology: GNN (lead), JAML (supporting), JWB (supporting)

Software: GNN

Validation: GNN, JAML, JWB

Visualization: GNN

Writing – original draft: GNN

Writing – review & editing: GNN (lead), JAML (supporting), JWB (supporting)

---

EVIDENCE REVIEW

# Illustrative report pairs from the performance evaluation of vigiTwin

This supplementary material presents fourteen selected report pairs from the performance evaluation of vigiTwin. The first seven are from the UMC precision set and the latter seven are from the three recall sets. For each pair, we present the original reference label, vigiMatch screening outcome, vigiTwin classification, findings from the Structured Case-Level Examination (SCLE) of the reference label, and the evidence underlying vigiTwin's assessment. The pairs were purposively selected to illustrate different classification outcomes and to provide insights into cases for which the SCLE considered the reference label genuinely ambiguous or possibly incorrect. They are illustrative examples rather than a random or representative sample. As an extra confidentiality measure, displayed ages, weights, and dates have been transformed while preserving the chronological order and temporal relationships of clinical events. All presented vigiTwin assessments, scores, and inconsistency penalties are based on the original, untransformed reports.

**MASKED** Select displayed values have been transformed.

# Pair 1 · Rich, matching details

| UMC label | vigiMatch screening | vigiTwin classification | SCLE of reference label |
| --- | --- | --- | --- |
| **Duplicate** | **Flagged** | **Duplicates** | **No apparent issue** |

**vigiTwin agrees with the reference label.**

INDEPENDENCE ASSESSMENT

## Non-independent

**PROBABILISTIC MATCHING**

**Matching score 10.5**

**The matching score of 10.5 exceeds the independence threshold of 1.0 and supports non-independence, falling in the compelling range.**

RELATIONSHIP ASSESSMENT

## Same case

**INCONSISTENCY ASSESSMENT**

**Inconsistency penalty 0.0**

**The total inconsistency penalty of 0.0 is below the same-case threshold of 4.0 for the compelling range.**

## Assessment at a glance

| | |
| --- | --- |
| **Context** | United Kingdom of Great Britain and Northern Ireland 2009 |
| **Anchor** | **citalopram**, **clopidogrel**, **doxazosin**, **enoxaparin**, **gliclazide**, **macrogol 3350;potassium;sodium bicarbonate;sodium chloride**, **omeprazole**, **pregabalin**, **quinine** |
| **Anchor N** | 2 reports |
| **Additional matching features** | death; neutropenia **+3.8**<br>2001-09-02 **+2.7**<br>69 years **+1.9**<br>2001-08-26 **+1.1**<br>2001-08-24 **+0.6**<br>Male **+0.3** |
| **Matching score** | 10.5 |
| **Inconsistencies** | *None* |
| **Penalty** | 0.0 |

### vigiTwin assessment summary

The reports share nine drug terms and two adverse event terms. The shared drug pattern defines an anchor population of two reports in United Kingdom of Great Britain and Northern Ireland in 2009. Additional matching evidence includes the shared adverse event pattern, sex, age and three clinical dates. The matching score of 10.5 exceeds the independence threshold of 1.0 and supports non-independence, falling in the compelling range, and the total inconsistency penalty of 0.0 is below the same-case threshold of 4.0 for the compelling range. The reports were classified as duplicates.

### Human interpretation

Rare combination of drugs that occur on no other report in all of VigiBase. Detailed clinical history matching, including three specific dates (albeit within the same month), two adverse event terms, as well as age and sex. No inconsistencies.

## 1. Report comparison

**Green: counted for the pair — matching evidence or anchor pattern** **Red: counted against it — a retained inconsistency, or a term that lowered the score** Neutral: everything else — unscored agreements, differences not recorded as inconsistencies, and blank cells, which mean the information was not reported.

| Characteristic | Report A | Report B |
| --- | --- | --- |
| Sex | **male**<br>“he was discharged 5 days later” | **male** |
| Age | **69 years** | **69 years** |
| Country | United Kingdom of Great Britain and Northern Ireland | United Kingdom of Great Britain and Northern Ireland |
| Report date | 2009-04-27 | 2009-05-04 |
| Overall adverse event onset | 2001-09-02<br>derived from the reported event and drug dates | 2001-09-02<br>derived from the reported event and drug dates |

### Drugs

| Report A | Report B | Presence |
| --- | --- | --- |
| **citalopram**<br>**2001-08-26** to —<br>Concomitant<br>20.00000 Mg milligram(s) | **citalopram**<br>**2001-08-26** to —<br>Concomitant<br>20.00000 Mg milligram(s) | **Both** |
| **clopidogrel**<br>Concomitant | **clopidogrel**<br>Concomitant | **Both** |
| **doxazosin**<br>Concomitant | **doxazosin**<br>Concomitant | **Both** |
| 4.00000 Mg milligram(s) | 4.00000 Mg milligram(s) | |
| **enoxaparin**<br>Concomitant | **enoxaparin**<br>Concomitant | **Both** |
| **gliclazide**<br>Concomitant | **gliclazide**<br>Concomitant | **Both** |
| **macrogol 3350;potassium;sodium bicarbonate;sodium chloride**<br>Concomitant | **macrogol 3350;potassium;sodium bicarbonate;sodium chloride**<br>Concomitant | **Both** |
| **omeprazole**<br>Concomitant | **omeprazole**<br>Concomitant | **Both** |
| **pregabalin**<br>**2001-08-24** to —<br>Suspected<br>225.00000 Mg milligram(s) | **pregabalin**<br>**2001-08-24** to —<br>Suspected<br>225.00000 Mg milligram(s) | **Both** |
| **quinine**<br>Concomitant | **quinine**<br>Concomitant | **Both** |

### Adverse events

| Report A | Report B | Presence |
|---|---|---|
| **death** | **death** | **Both** |
| **neutropenia**<br>**2001-09-02** | **neutropenia**<br>**2001-09-02** | **Both** |

## 2. Independence assessment

**Shared drug set (9 terms)**

**citalopram**; **clopidogrel**; **doxazosin**; **enoxaparin**; **gliclazide**; **macrogol 3350;potassium;sodium bicarbonate;sodium chloride**; **omeprazole**; **pregabalin**; **quinine**

**Shared adverse event set (2 terms)**

**death**; **neutropenia**

| Scope | Shared drug set | Shared AE set | Both sets |
|---|---|---|---|
| Global | 2 | 2,101 | 2 |
| United Kingdom of Great Britain and Northern Ireland | 2 | 65 | 2 |
| **United Kingdom of Great Britain and Northern Ireland, 2009** | **2** | 10 | 2 |

Counts include the two reports under review. The shaded row is the reporting context the rarity was judged in. The boxed count is the anchor population.

| Additional matching feature | Contribution to matching score (log scale) |
| --- | --- |
| **death; neutropenia** | **+3.8** |
| **2001-09-02** | **+2.7** |
| **69 years** | **+1.9** |
| **2001-08-26** | **+1.1** |
| **2001-08-24** | **+0.6** |
| **Male** | **+0.3** |
| **Total** | **+10.5** |

## 3. Relationship assessment

### Inconsistencies

*None*

**MASKED** Select displayed values have been transformed.

# Pair 2 · Matching dates and demographics

| UMC label | vigiMatch screening | vigiTwin classification | SCLE of reference label |
| --- | --- | --- | --- |
| **Duplicate** | **Flagged** | **Duplicates** | **No apparent issue** |

**vigiTwin agrees with the reference label.**

INDEPENDENCE ASSESSMENT

## Non-independent

**PROBABILISTIC MATCHING**

**Matching score 6.8**

**The matching score of 6.8 exceeds the independence threshold of 1.0 and supports non-independence, falling in the compelling range.**

RELATIONSHIP ASSESSMENT

## Same case

**INCONSISTENCY ASSESSMENT**

**Inconsistency penalty 0.0**

**The total inconsistency penalty of 0.0 is below the same-case threshold of 4.0 for the compelling range.**

## Assessment at a glance

| | |
| --- | --- |
| **Context** | United States of America 2018 |
| **Anchor** | **pirfenidone**, **sildenafil** |
| **Anchor N** | 31 reports -2.7 |
| **Additional matching features** | 2011-05-14 **+3.2**<br>2013-07-24 **+2.7**<br>83 years **+1.9**<br>death **+1.4**<br>Male **+0.3** |
| **Matching score** | 6.8 |
| **Inconsistencies** | *None* |
| **Penalty** | 0.0 |

## vigiTwin assessment summary

The reports share two drug terms and one adverse event term. The shared drug pattern occurs in 31 reports in United States of America in 2018 and defines the anchor population. Additional matching evidence includes the shared adverse event pattern, sex, age and two clinical dates. The matching score of 6.8 exceeds the independence threshold of 1.0 and supports non-independence, falling in the compelling range, and the total inconsistency penalty of 0.0 is below the same-case threshold of 4.0 for the compelling range. The reports were classified as duplicates.

### Human interpretation

The reports share two drugs and an adverse event that are co-reported 60 times in all of VigiBase. They further match on age and sex and two precise dates that are more than two years apart as well as age and sex. No inconsistencies.

## 1. Report comparison

**Green: counted for the pair — matching evidence or anchor pattern** **Red: counted against it — a retained inconsistency, or a term that lowered the score** Neutral: everything else — unscored agreements, differences not recorded as inconsistencies, and blank cells, which mean the information was not reported.

| Characteristic | Report A | Report B |
| --- | --- | --- |
| Sex | **male** | **male** |
| Age | **83 years** | **83 years** |
| Country | United States of America | United States of America |
| Report date | 2018-12-17 | 2018-12-17 |
| Overall adverse event onset | 2013-07-24 | 2013-07-24 |

### Drugs

| Report A | Report B | Presence |
| --- | --- | --- |
| **pirfenidone**<br>**2011-05-14** to **2013-07-24**<br>Suspected<br>534.00000 Mg milligram(s) | **pirfenidone**<br>**2011-05-14** to **2013-07-24**<br>Suspected<br>534.00000 Mg milligram(s) | **Both** |
| **sildenafil**<br>Concomitant | **sildenafil**<br>Concomitant | **Both** |

### Adverse events

| Report A | Report B | Presence |
| --- | --- | --- |
| **death** | **death** | **Both** |

## 2. Independence assessment

**Shared drug set (2 terms)**

**pirfenidone**; **sildenafil**

**Shared adverse event set (1 term)**

**death**

| Scope | Shared drug set | Shared AE set | Both sets |
| --- | --- | --- | --- |
| Global | 382 | 753,264 | 60 |
| United States of America | 311 | 558,803 | 54 |
| **United States of America, 2018** | **31** | 45,040 | 13 |

Counts include the two reports under review. The shaded row is the reporting context the rarity was judged in. The boxed count is the anchor population.

| Additional matching feature | Contribution to matching score (log scale) |
|---|---|
| **2011-05-14** | **+3.2** |
| **2013-07-24** | **+2.7** |
| **83 years** | **+1.9** |
| **death** | **+1.4** |
| **Male** | **+0.3** |
| Anchor population adjustment | **-2.7** |
| **Total** | **+6.8** |

## 3. Relationship assessment

### Inconsistencies

*None*

**MASKED** Select displayed values have been transformed.

3 OF 14

# Pair 3 · Common drug-event combination, large weight discrepancy

| UMC label | vigiMatch screening | vigiTwin classification | SCLE of reference label |
| --- | --- | --- | --- |
| **Non-duplicate** | **Flagged** | **Unrelated** | **No apparent issue** |

**vigiTwin agrees with the reference label.**

## INDEPENDENCE ASSESSMENT

**Independent**

**PROBABILISTIC MATCHING**

**Matching score -4.2**

**The matching score of -4.2 did not support rejection of independence, which required more than 1.0.**

## RELATIONSHIP ASSESSMENT

Not reached

**NOT REACHED**

The relationship question was not reached, because independence was not rejected.

## Assessment at a glance

| | |
| --- | --- |
| **Context** | United States of America 2020 |
| **Anchor** | **pegfilgrastim** + **device use error** |
| **Anchor N** | 2,286 reports -6.4 |
| **Additional matching features** | 51 years **+1.9**<br>Female **+0.3** |
| **Matching score** | -4.2 |
| **Inconsistencies** | 95.12 vs 52.7 kg **3.0**<br>2015-08-15 vs 2015-08-14 **0.4** |
| **Penalty** | 3.4 (not weighed) |

### vigiTwin assessment summary

The reports share one drug term and one adverse event term. This combination occurs in 2,286 reports in United States of America in 2020 and defines the anchor population. Additional matching evidence includes sex and age. The matching score of -4.2 did not support rejection of independence, which required more than 1.0, and the reports were classified as unrelated. One strong demographic inconsistency and one minor clinical date inconsistency were identified, but not weighed against the same-case tolerance: that comparison is only reached once independence is rejected.

### Human interpretation

Reports on very common drug-event combination (more than 2,000 reports from that country and year) Reports match on age and sex but given large anchor population this could be coincidental. In addition, very large difference in weight. Event onsets one day apart.

## 1. Report comparison

**Green: counted for the pair — matching evidence or anchor pattern** **Red: counted against it — a retained inconsistency, or a term that lowered the score** Neutral: everything else — unscored agreements, differences not recorded as inconsistencies, and blank cells, which mean the information was not reported.

| Characteristic | Report A | Report B |
| --- | --- | --- |
| Sex | **female** | **female** |
| Age | **51 years** | **51 years** |
| Country | United States of America | United States of America |
| Report date | 2020-04-30 | 2020-04-30 |
| Overall adverse event onset | **2015-08-15** | **2015-08-14** |
| Weight | **95.12 kg** | **52.7 kg** |

### Drugs

| Report A | Report B | Presence |
| --- | --- | --- |
| **pegfilgrastim**<br>Suspected<br>SOLUTION FOR INJECTION | **pegfilgrastim**<br>Suspected<br>SOLUTION FOR INJECTION | **Both** |

### Adverse events

| Report A | Report B | Presence |
| --- | --- | --- |
| **device use error** | **device use error** | **Both** |

## 2. Independence assessment

**Shared drug set (1 term)**

**pegfilgrastim**

**Shared adverse event set (1 term)**

**device use error**

| Scope | Shared drug set | Shared AE set | Both sets |
| --- | --- | --- | --- |
| Global | 100,247 | 30,691 | 4,892 |
| United States of America | 79,453 | 29,151 | 4,883 |
| **United States of America, 2020** | 8,005 | 3,791 | **2,286** |

Counts include the two reports under review. The shaded row is the reporting context the rarity was judged in. The boxed count is the anchor population.

| Additional matching feature | Contribution to matching score (log scale) |
| --- | --- |
| **51 years** | **+1.9** |
| **Female** | **+0.3** |
| Anchor population adjustment | **-6.4** |
| **Total** | **-4.2** |

## 3. Relationship assessment

### Inconsistencies

| Feature | Severity | Finding |
| --- | --- | --- |
| Weight | Strong (+3.0) | **95.12 kg** versus **52.7 kg** |
| Clinical dates | Minor (+0.4) | Overall adverse event onset date: **2015-08-15** versus **2015-08-14**, at least 1 day apart. |

**MASKED** Select displayed values have been transformed.

# Pair 4 · Very common device-expulsion, one report from literature

| UMC label | vigiMatch screening | vigiTwin classification | SCLE of reference label |
| --- | --- | --- | --- |
| **Non-duplicate** | **Flagged** | **Unrelated** | **No apparent issue** |

**vigiTwin agrees with the reference label.**

## INDEPENDENCE ASSESSMENT

**Independent**

**PROBABILISTIC MATCHING**

**Matching score -9.3**

**The matching score of -9.3 did not support rejection of independence, which required more than 1.0.**

## RELATIONSHIP ASSESSMENT

Not reached

**NOT REACHED**

The relationship question was not reached, because independence was not rejected.

## Assessment at a glance

| | |
| --- | --- |
| **Context** | Global |
| **Anchor** | **levonorgestrel** + **device expulsion** |
| **Anchor N** | 89,967 reports -9.6 |
| **Additional matching features** | Female **+0.3** |
| **Matching score** | -9.3 |
| **Inconsistencies** | 33 vs 32 years **0.4**<br>2021-12-13 vs 2021-12-12 **0.4**<br>Poland vs United States of America **0.4** |
| **Penalty** | 1.2 (not weighed) |

### vigiTwin assessment summary

The reports share one drug term and one adverse event term. This combination occurs in 89,967 reports in the global context and defines the anchor population. Additional matching evidence includes sex. The matching score of -9.3 did not support rejection of independence, which required more than 1.0, and the reports were classified as unrelated. One minor clinical date inconsistency and two minor demographic inconsistencies were identified, but not weighed against the same-case tolerance: that comparison is only reached once independence is rejected.

### Human interpretation

Reports share a very common levonorgestrel-device expulsion combination. The patients' reported ages differ by one year and event onsets by one day, and little additional distinctive information is shared. The reports are from different countries, and one is literature-derived.

## 1. Report comparison

**Green: counted for the pair — matching evidence or anchor pattern** **Red: counted against it — a retained inconsistency, or a term that lowered the score** Neutral: everything else — unscored agreements, differences not recorded as inconsistencies, and blank cells, which mean the information was not reported.

| Characteristic | Report A | Report B |
| --- | --- | --- |
| Sex | **female** | **female** |
| Age | **33 years** | **32 years** |
| Country | **Poland** | **United States of America** |
| Report date | 2021-12-19 | 2023-06-01 |
| Overall adverse event onset | **2021-12-13**<br>derived from the reported event and drug dates | **2021-12-12** |

### Drugs

| Report A | Report B | Presence |
| --- | --- | --- |
| **levonorgestrel**<br>2021-11-08 to 2021-12-13<br>Suspected<br>Intrauterine delivery system<br><br>2021-12 to —<br>Suspected<br>Intrauterine delivery system | **levonorgestrel**<br>2021-11-12 to 2021-12-12<br>Suspected<br>52.00000 Mg milligram(s) · Intrauterine delivery system | **Both** |

### Adverse events

| Report A | Report B | Presence |
| --- | --- | --- |
| **device expulsion**<br>2021-12-13 | **device expulsion** | **Both** |

## 2. Independence assessment

**Shared drug set (1 term)**

**levonorgestrel**

**Shared adverse event set (1 term)**

**device expulsion**

| Scope | Shared drug set | Shared AE set | Both sets |
|---|---|---|---|
| **Global** | 322,028 | 108,634 | **89,967** |

Counts include the two reports under review. The shaded row is the reporting context the rarity was judged in. The boxed count is the anchor population.

| Additional matching feature | Contribution to matching score (log scale) |
|---|---|
| **Female** | **+0.3** |
| Anchor population adjustment | **-9.6** |
| **Total** | **-9.3** |

## 3. Relationship assessment

### Inconsistencies

| Feature | Severity | Finding |
|---|---|---|
| Age | Minor (+0.4) | **33 years** versus **32 years** |
| Clinical dates | Minor (+0.4) | Overall adverse event onset date: **2021-12-13** versus **2021-12-12**, at least 1 day apart. |
| Country of origin | Minor (+0.4) | **Poland** versus **United States of America** |

**MASKED** Select displayed values have been transformed.

# Pair 5 · Distinctive shared drugs and adverse events

| UMC label | vigiMatch screening | vigiTwin classification | SCLE of reference label |
| --- | --- | --- | --- |
| **Non-duplicate** | **Flagged** | **Duplicates** | **Possibly incorrect** |

**vigiTwin disagrees with the reference label.**

INDEPENDENCE ASSESSMENT

## Non-independent

**PROBABILISTIC MATCHING**

**Matching score 10.6**

**The matching score of 10.6 exceeds the independence threshold of 1.0 and supports non-independence, falling in the compelling range.**

RELATIONSHIP ASSESSMENT

## Same case

**INCONSISTENCY ASSESSMENT**

**Inconsistency penalty 0.8**

**The total inconsistency penalty of 0.8 is below the same-case threshold of 4.0 for the compelling range.**

## Assessment at a glance

| | |
| --- | --- |
| **Context** | United States of America 2021 |
| **Anchor** | **alprazolam**, **hydrocodone;paracetamol**, **iron**, **levothyroxine**, **nitrofurantoin**, **olopatadine**, **oxycodone**, **prednisone**, **retinol**, **sarilumab**, **zolpidem** |
| **Anchor N** | 2 reports |
| **Additional matching features** | decubitus ulcer; drug effect less than expected **+7.6**<br>2018-08-20 **+2.7**<br>Female **+0.3** |
| **Matching score** | 10.6 |
| **Inconsistencies** | infected skin ulcer **0.4**<br>infection **0.4** |
| **Penalty** | 0.8 |

### vigiTwin assessment summary

The reports share eleven drug terms and two adverse event terms. The shared drug pattern defines an anchor population of two reports in United States of America in 2021. Additional matching evidence includes the shared adverse event pattern, sex and one clinical date. vigiTwin identified two minor adverse event inconsistencies. The matching score of 10.6 exceeds the independence threshold of 1.0 and supports non-independence, falling in the compelling range, and the total inconsistency penalty of 0.8 is below the same-case threshold of 4.0 for the compelling range. The reports were classified as duplicates.

### Human interpretation

The reports share a distinctive combination of eleven drugs and two adverse events, both of which occur on no other report in all of VigiBase. They also match on sex and a clinical date. The remaining differences are a combination product vs an unmapped drug record and different levels of specificity for infection-related events that are consistent with expected levels of variability in coding.

## 1. Report comparison

**Green: counted for the pair — matching evidence or anchor pattern** **Red: counted against it — a retained inconsistency, or a term that lowered the score** Neutral: everything else — unscored agreements, differences not recorded as inconsistencies, and blank cells, which mean the information was not reported.

| Characteristic | Report A | Report B |
| --- | --- | --- |
| Sex | **female** | **female** |
| Age | | |
| Country | United States of America | United States of America |
| Report date | 2021-04-23 | 2021-04-23 |

### Drugs

| Report A | Report B | Presence |
| --- | --- | --- |
| **alprazolam**<br>Concomitant<br>TABLET | **alprazolam**<br>Concomitant<br>TABLET | **Both** |
| **hydrocodone;paracetamol**<br>Concomitant | **hydrocodone;paracetamol**<br>Concomitant | **Both** |
| **iron**<br>Concomitant<br>TABLET | **iron**<br>Concomitant<br>TABLET | **Both** |
| **levothyroxine**<br>Concomitant<br>TABLET | **levothyroxine**<br>Concomitant<br>TABLET | **Both** |
| **nitrofurantoin**<br>Concomitant<br>CAPSULE | **nitrofurantoin**<br>Concomitant<br>CAPSULE | **Both** |
| **olopatadine**<br>Concomitant | **olopatadine**<br>Concomitant | **Both** |
| **oxycodone**<br>Concomitant<br>TABLET | **oxycodone**<br>Concomitant<br>TABLET | **Both** |
| **prednisone**<br>Concomitant<br>TABLET | **prednisone**<br>Concomitant<br>TABLET | **Both** |
| **retinol**<br>Concomitant<br>CAPSULE | **retinol**<br>Concomitant<br>CAPSULE | **Both** |
| **sarilumab**<br>**2018-08-20** to 2019-01<br>Suspected<br>200.00000 Mg milligram(s) · SOLUTION FOR INJECTION | **sarilumab**<br>**2018-08-20** to —<br>Suspected<br>SOLUTION FOR INJECTION | **Both** |
| **zolpidem**<br>Concomitant<br>TABLET | **zolpidem**<br>Concomitant<br>TABLET | **Both** |
| **drug name/s under assessment for who-dd**<br>Concomitant<br>TABLET | | A only |
| | **ascorbic acid;biotin;calcium;colecalciferol;copper;folic acid;iron;magnesium;manganese;nicotinamide;pantothenic acid;phosphorus;pyridoxine;retinol;riboflavin;vitamin b1 nos;vitamin b12 nos;vitamin e nos;zinc**<br>Concomitant<br>TABLET | B only |

## Adverse events

| Report A | Report B | Presence |
| --- | --- | --- |
| **decubitus ulcer** | **decubitus ulcer** | **Both** |
| **drug effect less than expected** | **drug effect less than expected** | **Both** |
| **infected skin ulcer** | | **A only** |
| | **infection** | **B only** |

## 2. Independence assessment

**Shared drug set (11 terms)**

**alprazolam**; **hydrocodone;paracetamol**; **iron**; **levothyroxine**; **nitrofurantoin**; **olopatadine**; **oxycodone**; **prednisone**; **retinol**; **sarilumab**; **zolpidem**

**Shared adverse event set (2 terms)**

**decubitus ulcer**; **drug effect less than expected**

| Scope | Shared drug set | Shared AE set | Both sets |
|---|---|---|---|
| Global | 2 | 2 | 2 |
| United States of America | 2 | 2 | 2 |
| **United States of America, 2021** | **2** | 2 | 2 |

Counts include the two reports under review. The shaded row is the reporting context the rarity was judged in. The boxed count is the anchor population.

| Additional matching feature | Contribution to matching score (log scale) |
|---|---|
| **decubitus ulcer; drug effect less than expected** | **+7.6** |
| **2018-08-20** | **+2.7** |
| **Female** | **+0.3** |
| **Total** | **+10.6** |

## 3. Relationship assessment

### Inconsistencies

| Feature | Severity | Finding |
|---|---|---|
| Adverse events | Minor (+0.4) | infected skin ulcer listed on report A without a matching HLT on report B. |
| Adverse events | Minor (+0.4) | infection listed on report B without a matching HLT on report A. |

**MASKED** Select displayed values have been transformed.

# Pair 6 · Distinctive drugs and adverse events, some unmatched clinical details

| UMC label | vigiMatch screening | vigiTwin classification | SCLE of reference label |
| --- | --- | --- | --- |
| **Non-duplicate** | **Flagged** | **Duplicates** | **Possibly incorrect** |

**vigiTwin disagrees with the reference label.**

## INDEPENDENCE ASSESSMENT

### Non-independent

**PROBABILISTIC MATCHING**

**Matching score 5.1**

**The matching score of 5.1 exceeds the independence threshold of 1.0 and supports non-independence, falling in the compelling range.**

## RELATIONSHIP ASSESSMENT

### Same case

**INCONSISTENCY ASSESSMENT**

**Inconsistency penalty 2.4**

**The total inconsistency penalty of 2.4 is below the same-case threshold of 4.0 for the compelling range.**

## Assessment at a glance

| | |
| --- | --- |
| **Context** | United States of America 2020 |
| **Anchor** | **blood pressure increased**, **bone pain**, **gastrointestinal disorder**, **gout**, **neuropathy peripheral**, **stress** |
| **Anchor N** | 2 reports |
| **Additional matching features** | bosutinib; dasatinib; nilotinib; ponatinib **+4.8**<br>Male **+0.3** |
| **Matching score** | 5.1 |
| **Inconsistencies** | candida infection; depression; face crushing; intentional dose omission; myalgia; pancreatitis; skin exfoliation **1.0**<br>imatinib **1.0**<br>product dose omission issue **0.4** |
| **Penalty** | 2.4 |

### vigiTwin assessment summary

The reports share four drug terms and six adverse event terms. The shared adverse event pattern defines an anchor population of two reports in United States of America in 2020. Additional matching evidence includes the shared drug pattern and sex. vigiTwin identified one moderate adverse event inconsistency, one moderate drug inconsistency and one minor adverse event inconsistency. The matching score of 5.1 exceeds the independence threshold of 1.0 and supports non-independence, falling in the compelling range, and the total inconsistency penalty of 2.4 is below the same-case threshold of 4.0 for the compelling range. The reports were classified as duplicates.

### Human interpretation

Matching adverse events occur only on these two reports and matching drugs on around 140 reports in all of VigiBase. Both reports are for males and list dose omission with different specificity. Beyond that, one report lists an additional suspected drug and six adverse events not reflected on the other report, which could reflect coding variability or differences in clinical pictures.

## 1. Report comparison

**Green: counted for the pair — matching evidence or anchor pattern** **Red: counted against it — a retained inconsistency, or a term that lowered the score** Neutral: everything else — unscored agreements, differences not recorded as inconsistencies, and blank cells, which mean the information was not reported.

| Characteristic | Report A | Report B |
| --- | --- | --- |
| Sex | **male** | **male** |
| Age | | 59 years |
| Country | United States of America | United States of America |
| Report date | 2020-06-29 | 2020-10-20 |

### Drugs

| Report A | Report B | Presence |
| --- | --- | --- |
| **bosutinib**<br>Suspected | **bosutinib**<br>Suspected<br>FILM-COATED TABLET | **Both** |
| **dasatinib**<br>Suspected | **dasatinib**<br>Suspected | **Both** |
| **nilotinib**<br>Suspected | **nilotinib**<br>Suspected | **Both** |
| **ponatinib**<br>Suspected | **ponatinib**<br>Suspected | **Both** |
| | **imatinib** | **B only** |
| | Suspected | |

### Adverse events

| Report A | Report B | Presence |
|---|---|---|
| **blood pressure increased** | **blood pressure increased** | **Both** |
| **bone pain** | **bone pain** | **Both** |
| **gastrointestinal disorder** | **gastrointestinal disorder** | **Both** |
| **gout** | **gout** | **Both** |
| **neuropathy peripheral** | **neuropathy peripheral** | **Both** |
| **stress** | **stress** | **Both** |
| **product dose omission issue** | | **A only** |
| | **electrocardiogram abnormal** | B only |
| | **tumour marker increased** | B only |
| | **candida infection** | **B only** |
| | **depression** | **B only** |
| | **face crushing** | **B only** |
| | **intentional dose omission** | **B only** |
| | **myalgia** | **B only** |
| | **pancreatitis** | **B only** |
| | **skin exfoliation** | **B only** |

## 2. Independence assessment

**Shared drug set (4 terms)**

**bosutinib**; **dasatinib**; **nilotinib**; **ponatinib**

**Shared adverse event set (6 terms)**

**blood pressure increased**; **bone pain**; **gastrointestinal disorder**; **gout**; **neuropathy peripheral**; **stress**

| Scope | Shared drug set | Shared AE set | Both sets |
|---|---|---|---|
| Global | 137 | 2 | 2 |
| United States of America | 61 | 2 | 2 |
| **United States of America, 2020** | 16 | **2** | 2 |

Counts include the two reports under review. The shaded row is the reporting context the rarity was judged in. The boxed count is the anchor population.

| Additional matching feature | Contribution to matching score (log scale) |
| --- | --- |
| **bosutinib; dasatinib; nilotinib; ponatinib** | **+4.8** |
| **Male** | **+0.3** |
| **Total** | **+5.1** |

## 3. Relationship assessment

### Inconsistencies

| Feature | Severity | Finding |
| --- | --- | --- |
| Adverse events | Moderate (+1.0) | candida infection; depression; face crushing; intentional dose omission; myalgia; pancreatitis; skin exfoliation listed on report B without a matching HLT on report A. |
| Drugs | Moderate (+1.0) | imatinib — key drug on report B absent from report A. |
| Adverse events | Minor (+0.4) | product dose omission issue listed on report A without a matching HLT on report B. |

**MASKED** Select displayed values have been transformed.

# Pair 7 · Common drug-device event, some diverging details

| UMC label | vigiMatch screening | vigiTwin classification | SCLE of reference label |
| --- | --- | --- | --- |
| **Duplicate** | **Flagged** | **Unrelated** | **Possibly incorrect** |

**vigiTwin disagrees with the reference label.**

## INDEPENDENCE ASSESSMENT

**Independent**

**PROBABILISTIC MATCHING**

**Matching score -5.1**

**The matching score of -5.1 did not support rejection of independence, which required more than 1.0.**

## RELATIONSHIP ASSESSMENT

Not reached

**NOT REACHED**

The relationship question was not reached, because independence was not rejected.

## Assessment at a glance

| | |
| --- | --- |
| **Context** | United States of America 2024 |
| **Anchor** | **evolocumab** + **device difficult to use**, **drug dose omission by device** |
| **Anchor N** | 9,087 reports -7.6 |
| **Additional matching features** | 78 years **+1.9**<br>2022 **+0.3**<br>Male **+0.3** |
| **Matching score** | -5.1 |
| **Inconsistencies** | product communication issue **0.4**<br>2022-12-28 vs 2022-12-27 **0.4** |
| **Penalty** | 0.8 (not weighed) |

### vigiTwin assessment summary

The reports share one drug term and two adverse event terms. This combination occurs in 9,087 reports in United States of America in 2024 and defines the anchor population. Additional matching evidence includes sex, age and one clinical date. The matching score of -5.1 did not support rejection of independence, which required more than 1.0, and the reports were classified as unrelated. One minor adverse event inconsistency and one minor clinical date inconsistency were identified, but not weighed against the same-case tolerance: that comparison is only reached once independence is rejected.

### Human interpretation

The reports share a drug and two device-related adverse events that are co-reported in thousands of reports, and the match on age and sex can be coincidental. The reported event onsets differ by one day.

## 1. Report comparison

**Green: counted for the pair — matching evidence or anchor pattern** **Red: counted against it — a retained inconsistency, or a term that lowered the score** Neutral: everything else — unscored agreements, differences not recorded as inconsistencies, and blank cells, which mean the information was not reported.

| Characteristic | Report A | Report B |
| --- | --- | --- |
| Sex | **male** | **male** |
| Age | **78 years** | **78 years** |
| Country | United States of America | United States of America |
| Report date | 2024-07-20 | 2024-07-20 |
| Overall adverse event onset | **2022-12-28** | **2022-12-27** |

### Drugs

| Report A | Report B | Presence |
| --- | --- | --- |
| **evolocumab**<br>**2022** to —<br>Suspected<br>140.00000 Mg milligram(s) · Solution for injection | **evolocumab**<br>**2022** to —<br>Suspected<br>140.00000 Mg milligram(s) · Solution for injection | **Both** |

### Adverse events

| Report A | Report B | Presence |
| --- | --- | --- |
| **device difficult to use** | **device difficult to use** | **Both** |
| **drug dose omission by device** | **drug dose omission by device** | **Both** |

| | |
|---|---|
| **product communication issue** | **A only** |

## 2. Independence assessment

**Shared drug set (1 term)**

**evolocumab**

**Shared adverse event set (2 terms)**

**device difficult to use**; **drug dose omission by device**

| Scope | Shared drug set | Shared AE set | Both sets |
|---|---|---|---|
| Global | 165,955 | 22,731 | 15,093 |
| United States of America | 144,573 | 22,382 | 14,989 |
| **United States of America, 2024** | 30,236 | 11,931 | **9,087** |

Counts include the two reports under review. The shaded row is the reporting context the rarity was judged in. The boxed count is the anchor population.

| Additional matching feature | Contribution to matching score (log scale) |
|---|---|
| **78 years** | **+1.9** |
| **2022** | **+0.3** |
| **Male** | **+0.3** |
| Anchor population adjustment | **-7.6** |
| **Total** | **-5.1** |

## 3. Relationship assessment

### Inconsistencies

| Feature | Severity | Finding |
|---|---|---|
| Adverse events | Minor (+0.4) | product communication issue listed on report A without a matching HLT on report B. |
| Clinical dates | Minor (+0.4) | Overall adverse event onset date: **2022-12-28** versus **2022-12-27**, at least 1 day apart. |

**MASKED** Select displayed values have been transformed.

# Pair 8 · Matching age, weight and partially specified treatment date

| FDA Gold label | vigiMatch screening | vigiTwin classification | SCLE of reference label |
| --- | --- | --- | --- |
| **Duplicate** | **Not flagged** | **Duplicates** | **No apparent issue** |

**vigiTwin agrees with the reference label.**

## INDEPENDENCE ASSESSMENT

### Non-independent

**PROBABILISTIC MATCHING**

**Matching score 7.9**

**The matching score of 7.9 exceeds the independence threshold of 1.0 and supports non-independence, falling in the compelling range.**

## RELATIONSHIP ASSESSMENT

### Same case

**INCONSISTENCY ASSESSMENT**

**Inconsistency penalty 0.4**

**The total inconsistency penalty of 0.4 is below the same-case threshold of 4.0 for the compelling range.**

## Assessment at a glance

| | |
| --- | --- |
| **Context** | United States of America 2019 |
| **Anchor** | **glossodynia**, **lip swelling** |
| **Anchor N** | 28 reports -2.6 |
| **Additional matching features** | 50.35 kg **+3.6**<br>baricitinib **+3.4**<br>93 years **+1.9**<br>2016-08 **+1.3**<br>Female **+0.3** |
| **Matching score** | 7.9 |
| **Inconsistencies** | therapy cessation **0.4** |
| **Penalty** | 0.4 |

### vigiTwin assessment summary

The reports share one drug term and two adverse event terms. The shared adverse event pattern occurs in 28 reports in United States of America in 2019 and defines the anchor population. Additional matching evidence includes the shared drug pattern, sex, age, weight and one clinical date. vigiTwin identified one minor adverse event inconsistency. The matching score of 7.9 exceeds the independence threshold of 1.0 and supports non-independence, falling in the compelling range, and the total inconsistency penalty of 0.4 is below the same-case threshold of 4.0 for the compelling range. The reports were classified as duplicates.

### Human interpretation

The reports share a drug, two adverse events, demographic characteristics, weight and a treatment start date recorded to month precision. The example illustrates the importance of patient weight and partially specified drug start dates, which vigiMatch does not consider. It also highlight the risk of overinterpreting nominal precision introduced by unit conversion (here from integer pounds to kg for weight).

## 1. Report comparison

**Green: counted for the pair — matching evidence or anchor pattern** **Red: counted against it — a retained inconsistency, or a term that lowered the score** Neutral: everything else — unscored agreements, differences not recorded as inconsistencies, and blank cells, which mean the information was not reported.

| Characteristic | Report A | Report B |
| --- | --- | --- |
| Sex | **female** | **female** |
| Age | **93 years** | **93 years** |
| Country | United States of America | United States of America |
| Report date | 2019-02-15 | 2019-02-15 |
| Weight | **50.35 kg** | **50.35 kg** |

### Drugs

| Report A | Report B | Presence |
| --- | --- | --- |
| **baricitinib**<br>**2016-08** to —<br>Suspected<br>1.00000 DF dosage form · COATED TABLET | **baricitinib**<br>**2016-08** to —<br>Suspected | **Both** |

### Adverse events

| Report A | Report B | Presence |
| --- | --- | --- |
| **glossodynia** | **glossodynia** | **Both** |
| **lip swelling** | **lip swelling** | **Both** |
| | **therapy cessation** | **B only** |

## 2. Independence assessment

**Shared drug set (1 term)**

**baricitinib**

**Shared adverse event set (2 terms)**

**glossodynia**; **lip swelling**

| Scope | Shared drug set | Shared AE set | Both sets |
|---|---|---|---|
| Global | 25,435 | 394 | 2 |
| United States of America | 4,059 | 244 | 2 |
| **United States of America, 2019** | 545 | **28** | 2 |

Counts include the two reports under review. The shaded row is the reporting context the rarity was judged in. The boxed count is the anchor population.

| Additional matching feature | Contribution to matching score (log scale) |
|---|---|
| **50.35 kg** | **+3.6** |
| **baricitinib** | **+3.4** |
| **93 years** | **+1.9** |
| **2016-08** | **+1.3** |
| **Female** | **+0.3** |
| Anchor population adjustment | **-2.6** |
| **Total** | **+7.9** |

## 3. Relationship assessment

### Inconsistencies

| Feature | Severity | Finding |
|---|---|---|
| Adverse events | Minor (+0.4) | therapy cessation listed on report B without a matching HLT on report A. |

**MASKED** Select displayed values have been transformed.

# Pair 9 · Extensive clinical overlap, minor coding differences

| FDA Gold label | vigiMatch screening | vigiTwin classification | SCLE of reference label |
| --- | --- | --- | --- |
| **Duplicate** | **Flagged** | **Duplicates** | **No apparent issue** |

**vigiTwin agrees with the reference label.**

INDEPENDENCE ASSESSMENT

## Non-independent

**PROBABILISTIC MATCHING**

**Matching score 17.2**

**The matching score of 17.2 exceeds the independence threshold of 1.0 and supports non-independence, falling in the compelling range.**

RELATIONSHIP ASSESSMENT

## Same case

**INCONSISTENCY ASSESSMENT**

**Inconsistency penalty 2.4**

**The total inconsistency penalty of 2.4 is below the same-case threshold of 4.0 for the compelling range.**

### Assessment at a glance

| | |
| --- | --- |
| **Context** | United States of America |
| **Anchor** | **attention deficit hyperactivity disorder**, **cardiac murmur**, **cardiac valve disease**, **cleft lip**, **cleft palate**, **ear disorder**, **emotional disorder**, **eustachian tube dysfunction** |
| **Anchor N** | 2 reports |
| **Additional matching features** | amitriptyline; amoxicillin; azithromycin; cetirizine; doxepin; drug name/s under assessment for who-dd; erythromycin; hydroxyzine; ibuprofen; iron; meclozine; phenazopyridine; rizatriptan; sertraline; spironolactone; sulfamethoxazole;trimethoprim; topiramate **+6.7**<br>1998-11-09 **+3.6**<br>1998-06-01 **+2.5**<br>1998-02-03 **+2.2**<br>1998-04-21 **+1.9**<br>Male **+0.3** |
| **Matching score** | 17.2 |
| **Inconsistencies** | ascorbic acid;biotin;calcium carbonate;chromium;colecalciferol;cupric oxide;cyanocobalamin;dl-alpha tocopherol;folic acid;iron;linoleic acid;linolenic acid;menadione;molybdenum;nicotinamide;omega-3 fatty acids;pantothenic acid;pyridoxine;riboflavin;selenium;thiamine;zinc **1.0**<br>vitamins nos **1.0**<br>decreased appetite **0.4** |
| **Penalty** | 2.4 |

### vigiTwin assessment summary

The reports share 17 drug terms and eight adverse event terms. The shared adverse event pattern defines an anchor population of two reports in United States of America, all years. Additional matching evidence includes the shared drug pattern, sex and four clinical dates. vigiTwin identified two moderate drug inconsistencies and one minor adverse event inconsistency. The matching score of 17.2 exceeds the independence threshold of 1.0 and supports non-independence, falling in the compelling range, and the total inconsistency penalty of 2.4 is below the same-case threshold of 4.0 for the compelling range. The reports were classified as duplicates.

### Human interpretation

The large set of shared drugs co-occur on only five reports in all of VigiBase and the shared AEs only on these two reports. The reports further match on four exact clinical dates. The differences in reported drugs are less severe than the vigiTwin inconsistency weights indicate as they may reflect variability in coding of vitamin combination products.

## 1. Report comparison

**Green: counted for the pair — matching evidence or anchor pattern** **Red: counted against it — a retained inconsistency, or a term that lowered the score** Neutral: everything else — unscored agreements, differences not recorded as inconsistencies, and blank cells, which mean the information was not reported.

| Characteristic | Report A | Report B |
| --- | --- | --- |
| Sex | **male** | **male** |
| Age | | |
| Country | United States of America | United States of America |
| Report date | 2014-12-21 | 2016-12-31 |

## Drugs

| Report A | Report B | Presence |
| --- | --- | --- |
| **amitriptyline**<br>Suspected<br>UNSPECIFIED | **amitriptyline**<br>1997-12-05 to 1998-12-14<br>Suspected | **Both** |
| **amoxicillin**<br>Suspected<br>UNSPECIFIED | **amoxicillin**<br>1998-06-17 to 1999-03-06<br>Suspected | **Both** |
| **azithromycin**<br>Suspected<br>UNSPECIFIED | **azithromycin**<br>1999-03-28 to —<br>Suspected | **Both** |
| **cetirizine**<br>Suspected<br>TABLET | **cetirizine**<br>1996-12-16 to 1999-03-26<br>Suspected<br>10.00000 Mg milligram(s) · TABLET | **Both** |
| **doxepin**<br>Suspected<br>CAPSULE | **doxepin**<br>1998-05-04 to 1998-12-14<br>Suspected<br>CAPSULE, HARD | **Both** |
| **drug name/s under assessment for who-dd**<br>Concomitant<br>UNSPECIFIED | **drug name/s under assessment for who-dd**<br>Concomitant | **Both** |
| **erythromycin**<br>Suspected<br>TABLET | **erythromycin**<br>1997-10-20 to 1998-12-14<br>Suspected<br>TABLET | **Both** |
| **hydroxyzine**<br>Suspected<br>CAPSULE | **hydroxyzine**<br>1999-03-13 to 1999-07-06<br>Suspected<br>CAPSULE, HARD | **Both** |
| **ibuprofen**<br>Suspected<br>UNSPECIFIED | **ibuprofen**<br>1998-10 to —<br>Suspected<br>800.00000 Mg milligram(s) | **Both** |
| **iron**<br>Concomitant<br>TABLET<br><br>Concomitant<br>UNSPECIFIED | **iron**<br>Concomitant<br><br>Concomitant<br>TABLET | **Both** |
| **meclozine**<br>Suspected<br>TABLET | **meclozine**<br>1999-03-06 to —<br>Suspected<br>TABLET | **Both** |
| **phenazopyridine**<br>Suspected<br>UNSPECIFIED | **phenazopyridine**<br>1999-01-29 to —<br>Suspected | **Both** |
| **rizatriptan**<br>Suspected<br>TABLETS | **rizatriptan**<br>Suspected<br>TABLET | **Both** |
| **sertraline**<br>Suspected<br>TABLET | **sertraline**<br>1997-10-20 to **1998-11-09**<br>Suspected<br>FILM-COATED TABLET | **Both** |
| **spironolactone**<br>Suspected<br>UNSPECIFIED | **spironolactone**<br>1998-07-17 to 1998-12-14<br>Suspected | **Both** |
| **sulfamethoxazole;trimethoprim**<br>Suspected<br>UNSPECIFIED | **sulfamethoxazole;trimethoprim**<br>1999-01-11 to —<br>Suspected | **Both** |
| **topiramate**<br>**1998-02-03** to **1998-04-21**<br>Suspected<br>100.00000 Mg milligram(s) · TABLETS<br><br>**1998-06-01** to **1998-11-09**<br>Suspected<br>100.00000 Mg milligram(s) · TABLETS | **topiramate**<br>Suspected<br>TABLET<br><br>**1998-02-03** to **1998-04-21**<br>Suspected<br>100.00000 Mg milligram(s) · TABLET<br><br>**1998-06-01** to **1998-11-09**<br>Suspected<br>100.00000 Mg milligram(s) · TABLET | **Both** |
| **vitamins nos**<br>Suspected<br>UNSPECIFIED | | **A only** |
| | **ascorbic acid;biotin;calcium carbonate;chromium;colecalciferol;cupric oxide;cyanocobalamin;dl-alpha tocopherol;folic acid;iron;linoleic acid;linolenic acid;menadione;molybdenum;nicotinamide;omega-3 fatty acids;pantothenic** | **B only** |
| | **acid;pyridoxine;riboflavin;selenium;thiamine;zinc**<br>1999-01-18 to —<br>Suspected | |

### Adverse events

| Report A | Report B | Presence |
|---|---|---|
| **attention deficit hyperactivity disorder** | **attention deficit hyperactivity disorder** | **Both** |
| **cardiac murmur** | **cardiac murmur** | **Both** |
| **cardiac valve disease** | **cardiac valve disease** | **Both** |
| **cleft lip** | **cleft lip** | **Both** |
| **cleft palate** | **cleft palate** | **Both** |
| **ear disorder** | **ear disorder** | **Both** |
| **emotional disorder** | **emotional disorder** | **Both** |
| **eustachian tube dysfunction** | **eustachian tube dysfunction** | **Both** |
| **foetal exposure during pregnancy** | | A only |
| | **maternal exposure during pregnancy** | B only |
| | **decreased appetite** | **B only** |

## 2. Independence assessment

#### Shared drug set (17 terms)

**amitriptyline**; **amoxicillin**; **azithromycin**; **cetirizine**; **doxepin**; **drug name/s under assessment for who-dd**; **erythromycin**; **hydroxyzine**; **ibuprofen**; **iron**; **meclozine**; **phenazopyridine**; **rizatriptan**; **sertraline**; **spironolactone**; **sulfamethoxazole;trimethoprim**; **topiramate**

#### Shared adverse event set (8 terms)

**attention deficit hyperactivity disorder**; **cardiac murmur**; **cardiac valve disease**; **cleft lip**; **cleft palate**; **ear disorder**; **emotional disorder**; **eustachian tube dysfunction**

| Scope | Shared drug set | Shared AE set | Both sets |
|---|---|---|---|
| Global | 5 | 2 | 2 |
| **United States of America** | 5 | **2** | 2 |

Counts include the two reports under review. The shaded row is the reporting context the rarity was judged in. The boxed count is the anchor population.

| Additional matching feature | Contribution to matching score (log scale) |
|---|---|
| **amitriptyline; amoxicillin; azithromycin; cetirizine; doxepin; drug name/s under assessment for who-dd; erythromycin; hydroxyzine; ibuprofen; iron; meclozine; phenazopyridine; rizatriptan; sertraline; spironolactone; sulfamethoxazole;trimethoprim; topiramate** | **+6.7** |
| **1998-11-09** | **+3.6** |
| **1998-06-01** | **+2.5** |
| **1998-02-03** | **+2.2** |
| **1998-04-21** | **+1.9** |
| **Male** | **+0.3** |
| **Total** | **+17.2** |

## 3. Relationship assessment

### Inconsistencies

| Feature | Severity | Finding |
|---|---|---|
| Drugs | Moderate (+1.0) | ascorbic acid;biotin;calcium carbonate;chromium;colecalciferol;cupric oxide;cyanocobalamin;dl-alpha tocopherol;folic acid;iron;linoleic acid;linolenic acid;menadione;molybdenum;nicotinamide;omega-3 fatty acids;pantothenic acid;pyridoxine;riboflavin;selenium;thiamine;zinc — key drug on report B absent from report A. |
| Drugs | Moderate (+1.0) | vitamins nos — key drug on report A absent from report B. |
| Adverse events | Minor (+0.4) | decreased appetite listed on report B without a matching HLT on report A. |

**MASKED** Select displayed values have been transformed.

# Pair 10 · Extensive clinical history overlap, different reported ages

| MHRA label | vigiMatch screening | vigiTwin classification | SCLE of reference label |
| --- | --- | --- | --- |
| **Duplicate** | **Flagged** | **Otherwise related** | **No apparent issue** |

**vigiTwin disagrees with the reference label.**

**INDEPENDENCE ASSESSMENT**

## Non-independent

**PROBABILISTIC MATCHING**

**Matching score 14.1**

**The matching score of 14.1 exceeds the independence threshold of 1.0 and supports non-independence, falling in the compelling range.**

**RELATIONSHIP ASSESSMENT**

## Different cases

**INCONSISTENCY ASSESSMENT**

**Inconsistency penalty 6.0**

**The total inconsistency penalty of 6.0 is at or above the same-case threshold of 4.0 for the compelling range.**

### Assessment at a glance

| | |
| --- | --- |
| **Context** | United Kingdom of Great Britain and Northern Ireland |
| **Anchor** | **acetylsalicylic acid**, **aripiprazole**, **atorvastatin**, **clonazepam**, **clozapine**, **domperidone**, **esomeprazole**, **furosemide**, **gliclazide**, **paracetamol**, **perindopril** |
| **Anchor N** | 2 reports |
| **Additional matching features** | chronic gastritis; diabetes mellitus; haemoglobin decreased; myelodysplastic syndrome; oesophagitis; platelet count increased; polyp; restless legs syndrome **+7.6**<br>2001-06-14 **+3.6**<br>2001-05-30 **+1.5**<br>1994 **+1.2**<br>Male **+0.3** |
| **Matching score** | 14.1 |
| **Inconsistencies** | 74 vs 67 years **3.0**<br>angina pectoris; aspiration; asthma; back pain; chest pain; chronic obstructive pulmonary disease; cough; crepitations; decreased appetite; dizziness; fatigue; gait disturbance; ileus paralytic; lower respiratory tract infection; lung opacity; malaise; mental impairment; myocardial ischaemia; pallor; pneumonia; pulmonary fibrosis; pyrexia; renal failure; sedation complication; sepsis; slow response to stimuli; sputum discoloured; tardive dyskinesia **1.0**<br>1998 vs 1994-04-09 **1.0**<br>2001 vs 1994 **1.0** |
| **Penalty** | 6.0 |

### vigiTwin assessment summary

The reports share eleven drug terms and eight adverse event terms. The shared drug pattern defines an anchor population of two reports in United Kingdom of Great Britain and Northern Ireland, all years. Additional matching evidence includes the shared adverse event pattern, sex and three clinical dates. vigiTwin identified one strong demographic inconsistency, one moderate adverse event inconsistency and two moderate clinical date inconsistencies. The matching score of 14.1 exceeds the independence threshold of 1.0 and supports non-independence, falling in the compelling range, and the total inconsistency penalty of 6.0 is at or above the same-case threshold of 4.0 for the compelling range. The reports were classified as related but not the same case.

### Human interpretation

The reports share eleven drugs, eight adverse events and several clinical dates, indicating substantial overlap in their recorded medical histories. The 7-year differences in reported age and overall adverse event onset may reflect differences in the time periods or clinical information captured by the two reports. Based on available data, reports could describe either the same or different adverse events in the same patient. Flagged by vigiMatch which has lower penalties for mismatching age and date of onset.

# 1. Report comparison

**Green: counted for the pair — matching evidence or anchor pattern** **Red: counted against it — a retained inconsistency, or a term that lowered the score** Neutral: everything else — unscored agreements, differences not recorded as inconsistencies, and blank cells, which mean the information was not reported.

| Characteristic | Report A | Report B |
| --- | --- | --- |
| Sex | **male** | **male** |
| Age | **74 years** | **67 years** |
| Country | United Kingdom of Great Britain and Northern Ireland | United Kingdom of Great Britain and Northern Ireland |
| Report date | 2009-09-17 | 2011-04-12 |
| Overall adverse event onset | **2001**<br>derived from the reported event and drug dates | **1994**<br>derived from the reported event and drug dates |

## Drugs

| Report A | Report B | Presence |
| --- | --- | --- |
| **acetylsalicylic acid**<br>**2001-05-30** to —<br>Concomitant<br>75.00000 Mg milligram(s) | **acetylsalicylic acid**<br>**2001-05-30** to —<br>Concomitant<br>75.00000 Mg milligram(s) | **Both** |
| **aripiprazole**<br>Suspected<br>5.00000 Mg milligram(s) | **aripiprazole**<br>Suspected<br>5.00000 Mg milligram(s) | **Both** |
| **atorvastatin**<br>Concomitant<br>40.00000 Mg milligram(s) | **atorvastatin**<br>Concomitant<br>40.00000 Mg milligram(s) | **Both** |
| **clonazepam**<br>**2001-06-14** to —<br>Concomitant<br>0.50000 Mg milligram(s) | **clonazepam**<br>**2001-06-14** to —<br>Concomitant<br>0.50000 Mg milligram(s) | **Both** |
| **clozapine**<br>**1998** to —<br>Suspected<br>350.00000 Mg milligram(s) | **clozapine**<br>**1994-04-09** to —<br>Suspected<br>125.00000 Mg milligram(s) · 245<br>**1994-04-09** to —<br>Suspected<br>300.00000 Mg milligram(s) · 245<br>**1994-04-09** to —<br>Suspected<br>75.00000 Mg milligram(s) · 245 | **Both** |
| **domperidone**<br>**2001-06-14** to —<br>Concomitant<br>10.00000 Mg milligram(s) | **domperidone**<br>**2001-06-14** to —<br>Concomitant<br>10.00000 Mg milligram(s) | **Both** |
| **esomeprazole**<br>**2001-05-30** to —<br>Concomitant<br>40.00000 Mg milligram(s) | **esomeprazole**<br>1997 to —<br>Concomitant<br>40.00000 Mg milligram(s)<br><br>**2001-05-30** to —<br>Concomitant<br>40.00000 Mg milligram(s) | **Both** |
| **furosemide**<br>**2001-05-30** to —<br>Concomitant<br>80.00000 Mg milligram(s) | **furosemide**<br>Concomitant<br>20.00000 Mg milligram(s)<br><br>**2001-05-30** to —<br>Concomitant<br>80.00000 Mg milligram(s) | **Both** |
| **gliclazide**<br>Concomitant<br>80.00000 Mg milligram(s) | **gliclazide**<br>Concomitant<br>40.00000 Mg milligram(s)<br><br>Concomitant<br>80.00000 Mg milligram(s) | **Both** |
| **paracetamol**<br>Concomitant<br>500.00000 Mg milligram(s) | **paracetamol**<br>Concomitant<br>500.00000 Mg milligram(s) | **Both** |
| **perindopril**<br>Concomitant | **perindopril**<br>Concomitant | **Both** |
| | **escitalopram**<br>Concomitant<br>15.00000 Mg milligram(s)<br><br>2000 to —<br>Concomitant<br>10.00000 Mg milligram(s) | B only |
| | **fluticasone;salmeterol**<br>Concomitant<br>250.00000 Mg milligram(s) | B only |
| | **isosorbide mononitrate**<br>**1994** to —<br>Concomitant<br>60.00000 Mg milligram(s) | **B only** |
| | **salbutamol**<br>**1994** to —<br>Concomitant<br>2.00000 DF dosage form | **B only** |

## Adverse events

| Report A | Report B | Presence |
| --- | --- | --- |
| **chronic gastritis**<br>2001 | **chronic gastritis**<br>2001 | **Both** |
| **diabetes mellitus**<br>**1994** | **diabetes mellitus**<br>**1994** | **Both** |
| **haemoglobin decreased** | **haemoglobin decreased**<br>2001-06-06 | **Both** |
| **myelodysplastic syndrome** | **myelodysplastic syndrome** | **Both** |
| **oesophagitis** | **oesophagitis**<br>1997 | **Both** |
| **platelet count increased** | **platelet count increased** | **Both** |
| **polyp**<br>2001-05 | **polyp**<br>2001-05 | **Both** |
| **restless legs syndrome** | **restless legs syndrome**<br>2000 | **Both** |
| | **neutrophil count increased**<br>2002-10-09 | B only |
| | **red blood cell count decreased** | B only |
| | **white blood cell count increased**<br>2002-10-09 | B only |
| | **angina pectoris** | **B only** |
| | **aspiration** | **B only** |
| | **asthma** | **B only** |
| | **back pain**<br>2001-12 | **B only** |
| | **chest pain**<br>2001-12 | **B only** |
| | **chronic obstructive pulmonary disease** | **B only** |
| | **cough** | **B only** |
| | **crepitations** | **B only** |
| | **decreased appetite** | **B only** |
| | **dizziness** | **B only** |
| | **fatigue** | **B only** |
| | | |
| | **gait disturbance** | **B only** |
| | **ileus paralytic** | **B only** |
| | **lower respiratory tract infection**<br>2001-12 | **B only** |
| | **lung opacity**<br>2002-06-05 | **B only** |
| | **malaise** | **B only** |
| | **mental impairment** | **B only** |
| | **myocardial ischaemia** | **B only** |
| | **pallor** | **B only** |
| | **pneumonia**<br>2001-12-05 | **B only** |
| | **pulmonary fibrosis** | **B only** |
| | **pyrexia** | **B only** |
| | **renal failure** | **B only** |
| | **sedation complication** | **B only** |
| | **sepsis** | **B only** |
| | **slow response to stimuli** | **B only** |
| | **sputum discoloured** | **B only** |
| | **tardive dyskinesia** | **B only** |

## 2. Independence assessment

### Shared drug set (11 terms)

**acetylsalicylic acid**; **aripiprazole**; **atorvastatin**; **clonazepam**; **clozapine**; **domperidone**; **esomeprazole**; **furosemide**; **gliclazide**; **paracetamol**; **perindopril**

### Shared adverse event set (8 terms)

**chronic gastritis**; **diabetes mellitus**; **haemoglobin decreased**; **myelodysplastic syndrome**; **oesophagitis**; **platelet count increased**; **polyp**; **restless legs syndrome**

| Scope | Shared drug set | Shared AE set | Both sets |
|---|---|---|---|
| Global | 2 | 2 | 2 |
| **United Kingdom of Great Britain and Northern Ireland** | **2** | 2 | 2 |

Counts include the two reports under review. The shaded row is the reporting context the rarity was judged in. The boxed count is the anchor population.

| Additional matching feature | Contribution to matching score (log scale) |
| --- | --- |
| **chronic gastritis; diabetes mellitus; haemoglobin decreased; myelodysplastic syndrome; oesophagitis; platelet count increased; polyp; restless legs syndrome** | **+7.6** |
| **2001-06-14** | **+3.6** |
| **2001-05-30** | **+1.5** |
| **1994** | **+1.2** |
| **Male** | **+0.3** |
| **Total** | **+14.1** |

## 3. Relationship assessment

### Inconsistencies

| Feature | Severity | Finding |
| --- | --- | --- |
| Age | Strong (+3.0) | **74 years** versus **67 years** |
| Adverse events | Moderate (+1.0) | angina pectoris; aspiration; asthma; back pain; chest pain; chronic obstructive pulmonary disease; cough; crepitations; decreased appetite; dizziness; fatigue; gait disturbance; ileus paralytic; lower respiratory tract infection; lung opacity; malaise; mental impairment; myocardial ischaemia; pallor; pneumonia; pulmonary fibrosis; pyrexia; renal failure; sedation complication; sepsis; slow response to stimuli; sputum discoloured; tardive dyskinesia listed on report B without a matching HLT on report A. |
| Clinical dates | Moderate (+1.0) | Drug start date for clozapine: **1998** versus **1994-04-09**, at least 1363 days apart. |
| Clinical dates | Moderate (+1.0) | Overall adverse event onset date: **2001** versus **1994**, at least 2193 days apart; severity reduced because exact match with date 2001 on other report. |

**MASKED** Select displayed values have been transformed.

11 OF 14

# Pair 11 · Common drug-event combination, limited clinical details

| FDA Silver label | vigiMatch screening | vigiTwin classification | SCLE of reference label |
| --- | --- | --- | --- |
| **Duplicate** | **Not flagged** | **Unrelated** | **Genuinely ambiguous** |

**vigiTwin disagrees with the reference label.**

## INDEPENDENCE ASSESSMENT

**Independent**

**PROBABILISTIC MATCHING**

**Matching score -2.2**

**The matching score of -2.2 did not support rejection of independence, which required more than 1.0.**

## RELATIONSHIP ASSESSMENT

Not reached

**NOT REACHED**

The relationship question was not reached, because independence was not rejected.

## Assessment at a glance

| | |
| --- | --- |
| **Context** | United States of America 2020 |
| **Anchor** | **aztreonam** + **cystic fibrosis** |
| **Anchor N** | 232 reports -4.4 |
| **Additional matching features** | 32 years **+1.9**<br>Female **+0.3** |
| **Matching score** | -2.2 |
| **Inconsistencies** | infection **0.4** |
| **Penalty** | 0.4 (not weighed) |

## vigiTwin assessment summary

The reports share one drug term and one adverse event term. This combination occurs in 232 reports in United States of America in 2020 and defines the anchor population. Additional matching evidence includes sex and age. The matching score of -2.2 did not support rejection of independence, which required more than 1.0, and the reports were classified as unrelated. One minor adverse event inconsistency was identified, but not weighed against the same-case tolerance: that comparison is only reached once independence is rejected.

### Human interpretation

The reports are for a frequently reported drug-event combination, with matching patient age and sex but no dates or other demographics. The available data considered insufficient to rule out independent report origins. One report lists nine additional concomitant drugs and an additional adverse event, although the significance of these differences is uncertain.

## 1. Report comparison

**Green: counted for the pair — matching evidence or anchor pattern** **Red: counted against it — a retained inconsistency, or a term that lowered the score** Neutral: everything else — unscored agreements, differences not recorded as inconsistencies, and blank cells, which mean the information was not reported.

| Characteristic | Report A | Report B |
| --- | --- | --- |
| Sex | **female** | **female** |
| Age | **32 years** | **32 years** |
| Country | United States of America | United States of America |
| Report date | 2020-03-12 | 2020-03-12 |
| Overall adverse event onset | | 2019-03-04 |

### Drugs

| Report A | Report B | Presence |
| --- | --- | --- |
| **aztreonam**<br>Suspected<br>75.00000 Mg milligram(s) · INHALATION VAPOUR, LIQUID | **aztreonam**<br>Suspected<br>INHALATION VAPOUR, LIQUID<br>2008-11-21 to —<br>Suspected<br>75.00000 Mg milligram(s) · INHALATION VAPOUR, LIQUID | **Both** |
| **azithromycin**<br>Concomitant | | A only |
| **dornase alfa**<br>Concomitant | | A only |
| **elexacaftor;ivacaftor;tezacaftor**<br>Concomitant | | A only |
| **lactobacillus acidophilus**<br>Concomitant | | A only |
| **montelukast**<br>Concomitant | | A only |
| **omeprazole**<br>Concomitant | | A only |
| **pancreatin**<br>Concomitant | | A only |
| **salbutamol**<br>Concomitant | | A only |
| **sodium chloride**<br>Concomitant | | A only |

### Adverse events

| Report A | Report B | Presence |
|---|---|---|
| **cystic fibrosis** | **cystic fibrosis** | **Both** |
| **infection** | | **A only** |

## 2. Independence assessment

**Shared drug set (1 term)**

**aztreonam**

**Shared adverse event set (1 term)**

**cystic fibrosis**

| Scope | Shared drug set | Shared AE set | Both sets |
|---|---|---|---|
| Global | 25,568 | 4,889 | 2,835 |
| United States of America | 16,515 | 4,416 | 2,753 |
| **United States of America, 2020** | 1,620 | 413 | **232** |

Counts include the two reports under review. The shaded row is the reporting context the rarity was judged in. The boxed count is the anchor population.

| Additional matching feature | Contribution to matching score (log scale) |
|---|---|
| **32 years** | **+1.9** |
| **Female** | **+0.3** |
| Anchor population adjustment | **-4.4** |
| **Total** | **-2.2** |

## 3. Relationship assessment

### Inconsistencies

| Feature | Severity | Finding |
|---|---|---|
| Adverse events | Minor (+0.4) | infection listed on report A without a matching HLT on report B. |

**MASKED** Select displayed values have been transformed.

# Pair 12 · Shared source, distinct cases

| MHRA label | vigiMatch screening | vigiTwin classification | SCLE of reference label |
| --- | --- | --- | --- |
| **Duplicate** | **Flagged** | **Otherwise related** | **Possibly incorrect** |

**vigiTwin disagrees with the reference label.**

INDEPENDENCE ASSESSMENT

## Non-independent

**SHARED SOURCE**

**Independence was rejected on direct evidence of a shared source.**

RELATIONSHIP ASSESSMENT

## Different cases

**INDIVIDUAL IDS**

**Differing comparable individual identifiers**

**The reports were assessed on source context alone.**

## Assessment at a glance

| | |
| --- | --- |
| **Context** | United Kingdom of Great Britain and Northern Ireland 2017 |
| **Anchor** | **cannabis sativa**, **tramadol** |
| **Anchor N** | 2 reports |
| **Additional matching features** | dependence; dysarthria; psychomotor hyperactivity; substance abuse **+7.6** |
| **Matching score** | 7.6 |
| **Inconsistencies** | *None* |
| **Penalty** | 0.0 (not weighed) |

## vigiTwin assessment summary

The reports share two drug terms and four adverse event terms. The shared drug pattern defines an anchor population of two reports in United Kingdom of Great Britain and Northern Ireland in 2017. Additional matching evidence includes the shared adverse event pattern. Beyond the clinical overlap, both reports cite the same source but carry different case identifiers within it, so they describe different individuals (a shared external source). Independence was rejected on direct evidence of a shared source, and the reports were assessed on source context alone. The reports were classified as related but not the same case.

### Human interpretation

The reports share several drug and adverse event terms and refer to the same external source, which appears to have described two different individuals. The narrative descriptions are identical, including some precise clinical details likely pertaining to one individual, but one says 'This case concerns Patient 1' on the other 'This case concerns Patient 2'.

## 1. Report comparison

**Green: counted for the pair — matching evidence or anchor pattern** **Red: counted against it — a retained inconsistency, or a term that lowered the score** Neutral: everything else — unscored agreements, differences not recorded as inconsistencies, and blank cells, which mean the information was not reported.

| Characteristic | Report A | Report B |
| --- | --- | --- |
| Sex | | |
| Age | | |
| Country | United Kingdom of Great Britain and Northern Ireland | United Kingdom of Great Britain and Northern Ireland |
| Report date | 2017-03-29 | 2017-06-17 |

### Drugs

| Report A | Report B | Presence |
| --- | --- | --- |
| **cannabis sativa**<br>Concomitant | **cannabis sativa**<br>Suspected | **Both** |
| **tramadol**<br>Suspected | **tramadol**<br>Suspected | **Both** |

### Adverse events

| Report A | Report B | Presence |
| --- | --- | --- |
| **dependence** | **dependence** | **Both** |
| **dysarthria** | **dysarthria** | **Both** |
| **psychomotor hyperactivity** | **psychomotor hyperactivity** | **Both** |
| **substance abuse** | **substance abuse** | **Both** |

## 2. Independence assessment

**Shared drug set (2 terms)**

**cannabis sativa**; **tramadol**

**Shared adverse event set (4 terms)**

**dependence**; **dysarthria**; **psychomotor hyperactivity**; **substance abuse**

| Scope | Shared drug set | Shared AE set | Both sets |
| --- | --- | --- | --- |
| Global | 895 | 2 | 2 |
| United Kingdom of Great Britain and Northern Ireland | 19 | 2 | 2 |
| **United Kingdom of Great Britain and Northern Ireland, 2017** | **2** | 2 | 2 |

Counts include the two reports under review. The shaded row is the reporting context the rarity was judged in. The boxed count is the anchor population.

| Additional matching feature | Contribution to matching score (log scale) |
| --- | --- |
| **dependence; dysarthria; psychomotor hyperactivity; substance abuse** | **+7.6** |
| **Total** | **+7.6** |

### Source context

| | |
| --- | --- |
| **Verdict** | **Shared source, but different cases within it** |
| **Shared external source** | **Source 1** |
| **Cases within the source** | Case labels within the source were compared and name different cases. |

## 3. Relationship assessment

### Decided on source context

| Feature | Severity | Finding |
| --- | --- | --- |
| Source and case identifiers | Decisive | Same source identifier but different comparable case-within-source identifiers. |

### Inconsistencies

*None*

**MASKED** Select displayed values have been transformed.

# Pair 13 · Similar exposures, different congenital abnormalities

| FDA Gold label | vigiMatch screening | vigiTwin classification | SCLE of reference label |
| --- | --- | --- | --- |
| **Duplicate** | **Not flagged** | **Unrelated** | **Possibly incorrect** |

**vigiTwin disagrees with the reference label.**

## INDEPENDENCE ASSESSMENT

**Independent**

**PROBABILISTIC MATCHING**

**Matching score -1.7**

**The matching score of -1.7 did not support rejection of independence, which required more than 1.0.**

## RELATIONSHIP ASSESSMENT

Not reached

**NOT REACHED**

The relationship question was not reached, because independence was not rejected.

## Assessment at a glance

| | |
| --- | --- |
| **Context** | United States of America 2010 |
| **Anchor** | **meclozine** + **exposure during pregnancy** |
| **Anchor N** | 11 reports -1.7 |
| **Additional matching features** | *None* |
| **Matching score** | -1.7 |
| **Inconsistencies** | cleft lip **0.4**<br>ventricular septal defect **0.4** |
| **Penalty** | 0.8 (not weighed) |

## vigiTwin assessment summary

The reports share one drug term and one adverse event term. This combination occurs in 11 reports in United States of America in 2010 and defines the anchor population. The matching score of -1.7 did not support rejection of independence, which required more than 1.0, and the reports were classified as unrelated. Two minor adverse event inconsistencies were identified, but not weighed against the same-case tolerance: that comparison is only reached once independence is rejected.

### Human interpretation

The reports describe exposure to the same drug during pregnancy but lack demographic details and relate to clinically distinct congenital malformations. Beyond that, there is no additional information to distinguish these reports from others with similar exposures.

## 1. Report comparison

**Green: counted for the pair — matching evidence or anchor pattern** **Red: counted against it — a retained inconsistency, or a term that lowered the score** Neutral: everything else — unscored agreements, differences not recorded as inconsistencies, and blank cells, which mean the information was not reported.

| Characteristic | Report A | Report B |
| --- | --- | --- |
| Sex | | |
| Age | | |
| Country | United States of America | United States of America |
| Report date | 2010-09-19 | 2010-09-19 |

### Drugs

| Report A | Report B | Presence |
| --- | --- | --- |
| **meclozine**<br>Suspected | **meclozine**<br>Suspected | **Both** |

### Adverse events

| Report A | Report B | Presence |
| --- | --- | --- |
| **exposure during pregnancy** | **exposure during pregnancy** | **Both** |
| **ventricular septal defect** | | **A only** |
| | **cleft lip** | **B only** |

## 2. Independence assessment

**Shared drug set (1 term)**

**meclozine**

**Shared adverse event set (1 term)**

**exposure during pregnancy**

| Scope | Shared drug set | Shared AE set | Both sets |
| --- | --- | --- | --- |
| Global | 21,944 | 93,400 | 46 |
| United States of America | 21,099 | 52,112 | 42 |
| **United States of America, 2010** | 472 | 4,536 | **11** |

Counts include the two reports under review. The shaded row is the reporting context the rarity was judged in. The boxed count is the anchor population.

## 3. Relationship assessment

### Inconsistencies

| Feature | Severity | Finding |
| --- | --- | --- |
| Adverse events | Minor (+0.4) | cleft lip listed on report B without a matching HLT on report A. |
| Adverse events | Minor (+0.4) | ventricular septal defect listed on report A without a matching HLT on report B. |

**MASKED** Select displayed values have been transformed.

# Pair 14 · Common drug, different dates and adverse events

| FDA Silver label | vigiMatch screening | vigiTwin classification | SCLE of reference label |
| --- | --- | --- | --- |
| **Duplicate** | **Not flagged** | **Unrelated** | **Possibly incorrect** |

**vigiTwin disagrees with the reference label.**

## INDEPENDENCE ASSESSMENT

**Independent**

**PROBABILISTIC MATCHING**

**Matching score -7.2**

**The matching score of -7.2 did not support rejection of independence, which required more than 1.0.**

## RELATIONSHIP ASSESSMENT

Not reached

**NOT REACHED**

The relationship question was not reached, because independence was not rejected.

## Assessment at a glance

| | |
| --- | --- |
| **Context** | United States of America |
| **Anchor** | **tacrolimus** |
| **Anchor N** | 68,033 reports -9.4 |
| **Additional matching features** | 40 years **+1.9**<br>Female **+0.3** |
| **Matching score** | -7.2 |
| **Inconsistencies** | alopecia; application site reaction; chemotherapy; fear **1.0**<br>2002-01-10 vs 2004 **1.0**<br>pimecrolimus **1.0**<br>Most granular shared MedDRA level: HLT. **0.4** |
| **Penalty** | 3.4 (not weighed) |

### vigiTwin assessment summary

The reports share one drug term and no adverse event terms. The shared drug pattern occurs in 68,033 reports in United States of America, all years and defines the anchor population. Additional matching evidence includes sex and age. The matching score of -7.2 did not support rejection of independence, which required more than 1.0, and the reports were classified as unrelated. One moderate adverse event inconsistency, one moderate clinical date inconsistency, one moderate drug inconsistency and one minor adverse event inconsistency were identified, but not weighed against the same-case tolerance: that comparison is only reached once independence is rejected.

### Human interpretation

The reports involve tacrolimus in the context of breast cancer, but have no matching adverse event terms. Given the large number of reports on this drug, coincidental matching on age and sex cannot be ruled out. Differences in treatment dates and additional reported medications further distinguish their clinical histories.

## 1. Report comparison

**Green: counted for the pair — matching evidence or anchor pattern** **Red: counted against it — a retained inconsistency, or a term that lowered the score** Neutral: everything else — unscored agreements, differences not recorded as inconsistencies, and blank cells, which mean the information was not reported.

| Characteristic | Report A | Report B |
| --- | --- | --- |
| Sex | **female** | **female** |
| Age | **40 years** | **40 years** |
| Country | United States of America | United States of America |
| Report date | 2007-10-02 | 2009-10-05 |
| Weight | 55.3 kg | |

### Drugs

| Report A | Report B | Presence |
| --- | --- | --- |
| **tacrolimus**<br>**2002-01-10** to 2003-01-24<br>Suspected | **tacrolimus**<br>**2004** to —<br>Suspected | **Both** |
| **pimecrolimus**<br>2002-01-10 to 2003-01-24<br>Suspected | | **A only** |

### Adverse events

| Report A | Report B | Presence |
| --- | --- | --- |
| **alopecia** | | **A only** |
| **application site reaction** | | **A only** |
| **chemotherapy** | | **A only** |
| **fear** | | **A only** |
| **breast cancer stage ii** | | A only |
| | **breast cancer** | B only |

## 2. Independence assessment

**Shared drug set (1 term)**

**tacrolimus**

| Scope | Shared drug set | Shared AE set | Both sets |
|---|---|---|---|
| Global | 166,113 | | |
| **United States of America** | **68,033** | | |

Counts include the two reports under review. The shaded row is the reporting context the rarity was judged in. The boxed count is the anchor population.

| Additional matching feature | Contribution to matching score (log scale) |
|---|---|
| **40 years** | **+1.9** |
| **Female** | **+0.3** |
| Anchor population adjustment | **-9.4** |
| **Total** | **-7.2** |

## 3. Relationship assessment

### Inconsistencies

| Feature | Severity | Finding |
|---|---|---|
| Adverse events | Moderate (+1.0) | alopecia; application site reaction; chemotherapy; fear listed on report A without a matching HLT on report B. |
| Clinical dates | Moderate (+1.0) | Drug start date for tacrolimus: **2002-01-10** versus **2004**, at least 721 days apart. |
| Drugs | Moderate (+1.0) | pimecrolimus — key drug on report A absent from report B. |
| Adverse events | Minor (+0.4) | Most granular shared MedDRA level: HLT. |

vigiTwin 1.3.0 · several pipeline runs; see each case · vigitwin.review_html, evidence format · rendered 2026-11-21 07:28 UTC. Prepared for publication. Displayed values have been transformed, and the assessments, scores, contributions and penalties are those of the original reports. Cleared for public sharing by the study's disclosure reviewer.